\documentclass[letterpaper]{article}
\usepackage[preprint]{aaai2027}
\copyrighttext{Author-prepared accepted manuscript, AAAI-27. Copyright \copyright{} 2027, Association for the Advancement of Artificial Intelligence.}
\usepackage[hyphens]{url}
\usepackage{graphicx}
\usepackage{natbib}
\usepackage{caption}
\usepackage{amsmath}
\usepackage{amssymb}
\usepackage{booktabs}
\usepackage{pifont}

\title{DAMoE-DETR: Adaptive Mixture-of-Experts Feature Transformation for Density-Heterogeneous Tiny Object Detection}

\author{
    Chao Dong\textsuperscript{\rm 1}\equalcontrib,
    Xi Xu\textsuperscript{\rm 2}\equalcontrib,
    Song-Liang Pan\textsuperscript{\rm 1},
    Sichuang Li\textsuperscript{\rm 1},\\
    Bo-Wen Zhang\textsuperscript{\rm 1}\corresponding,
    Junran Peng\textsuperscript{\rm 1,3},
    Xiaobin Zhu\textsuperscript{\rm 1}
}
\affiliations{
    \textsuperscript{\rm 1}School of Computer \& Communication Engineering, University of Science and Technology Bei{}jing, Bei{}jing 100083, China\\
    \textsuperscript{\rm 2}China Satellite Communications Co., Ltd., Bei{}jing 100190, China\\
    \textsuperscript{\rm 3}Shunde Innovation School, University of Science and Technology Bei{}jing, Foshan 528399, China\\
    \{dongchao, pansl, m202421040\}@xs.ustb.edu.cn, xuxi@chinasatcom.com\\
    \{bowenzhang, pengjunran, zhuxiaobin\}@ustb.edu.cn
}

\begin{document}

\maketitle

\begin{abstract}
	
Aerial images often contain crowded clusters and isolated tiny objects within the same scene, creating conflicting contextual requirements: dense regions require localized processing to separate adjacent instances, whereas sparse and background-dominated regions benefit from broader context to suppress false positives. Existing density-guided detectors mainly use density to reweight or select features or to adapt object queries, while retaining largely shared feature transformations across spatial locations. We therefore recast density from an importance cue into a routing signal that determines which feature transformation is applied at each location, and propose Density-Adaptive Mixture-of-Experts DETR (DAMoE-DETR). In the encoder, the Global--Local Adaptive Mixture-of-Experts (GLA-MoE) sparsely routes spatial tokens among multi-kernel experts using semantic and local spatial cues, with density-thresholded supervision favoring fine-grained processing in crowded clusters. Before decoding, the Density-Conditioned Mixture-of-Experts (DC-MoE) conditions encoder-memory projection on a predicted density prior, while the density pathway further supports feature refinement and dynamic query allocation. Routing analysis shows that the learned experts progressively favor smaller receptive fields as local density increases, while TIDE analysis shows reduced contributions from false-positive, false-negative, and missed-detection errors. DAMoE-DETR improves the D-FINE-S baseline by 5.5 AP on AI-TOD-v2, achieving 34.5 AP and 70.2 $\mathrm{AP}_{50}$, and obtains 38.7 AP on VisDrone and 61.9 AP on HazyDet.
	
\end{abstract}

\section{Introduction}

\begin{figure}[t]
	\centering
	\includegraphics[width=\linewidth]{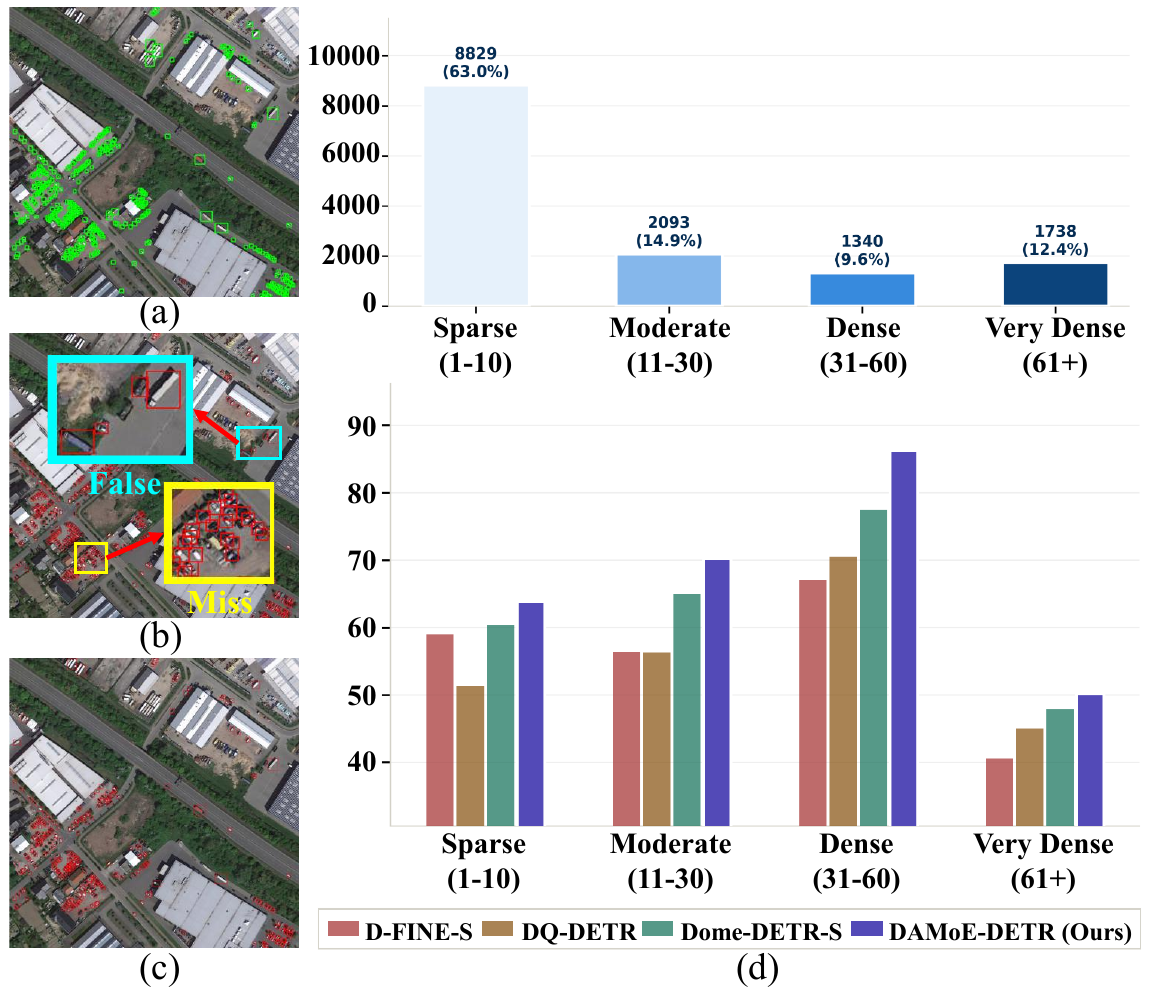}
	\caption{Density heterogeneity in aerial scenes. (a) Ground truth with dense and sparse regions. (b) Typical missed detections and false positives. (c) DAMoE-DETR predictions. (d) AI-TOD-v2 test-image counts by image-level instance-count group (top) and corresponding $\mathrm{AP}_{50}$ results (bottom).}
	\label{fig1}
\end{figure}

Aerial tiny-object detection must identify objects only a few pixels wide while suppressing false alarms across large background regions~\cite{xu2022detecting}. Beyond their small size, crowded regions require fine-grained separation of adjacent instances, whereas isolated targets in sparse regions require broader context for reliable target--background discrimination~\cite{Zhang2023RemoteSensingSurvey}. Figure~\ref{fig1} illustrates dense clusters and isolated targets coexisting within the same image, a characteristic form of density heterogeneity in aerial imagery~\cite{cheng2023towards}. These contrasting conditions create region-dependent feature-processing demands that uniform transformations cannot meet.

Reliable tiny-object detection in aerial imagery depends on context across spatial ranges~\cite{li2023large}. PKINet~\cite{cai2024poly} combines multiple kernel sizes to capture objects across scales and their local context, whereas LSKNet~\cite{li2023large} dynamically adjusts large spatial kernels to model object-specific contextual ranges. Beyond kernel adaptation, MoEs support conditional feature transformation through context-dependent routing among specialized experts. AdaMV-MoE adapts expert activation to task complexity~\cite{Chen2023AdaMV}, whereas YOLO-Master selects experts according to image-level scene complexity~\cite{lin2026yolomaster}. However, these methods do not explicitly condition feature transformations on within-image density variation.

Density-guided DETRs use density estimates for feature reweighting, region selection, and query adaptation. DQ-DETR~\cite{huang2024dq} uses density-derived spatial and channel attention to enhance encoder features and adjusts query number and positions using predicted counts and density maps. Dome-DETR~\cite{hu2025dome} uses density-derived masks to focus computation on informative windows and adapt query initialization. However, these methods rarely use density to adapt feature transformations across locations to the processing demands of crowded and sparse regions.

To address this gap, we propose Density-Adaptive Mixture-of-Experts DETR (DAMoE-DETR), a DETR-style detector. DAMoE-DETR extends density guidance to routing among learned feature transformations. In the encoder, a Global--Local Adaptive Mixture-of-Experts (GLA-MoE) routes each spatial token to a sparse subset of multi-kernel experts using semantic and local spatial cues under density-support supervision, enabling spatially adaptive receptive fields. In the decoder, a Density-Conditioned Mixture-of-Experts (DC-MoE) conditions expert routing for encoder-memory projection on a predicted density prior before query initialization. The density pathway further guides feature refinement and dynamic query allocation. Experiments on AI-TOD-v2, VisDrone, and HazyDet demonstrate strong detection performance across diverse aerial scenes.

Our main contributions are summarized as follows:

\begin{itemize}
\item We propose DAMoE-DETR, extending density guidance from feature reweighting, region selection, and query adaptation to routing among feature transformations.
	
\item GLA-MoE enables spatially adaptive receptive fields through multi-kernel routing with semantic and local cues under density-support supervision.
	
\item DC-MoE conditions expert routing for encoder-memory projection on a predicted spatially aligned density prior before query initialization.

\item Experiments on AI-TOD-v2, VisDrone, and HazyDet demonstrate the effectiveness of DAMoE-DETR across density patterns, object scales, and visibility conditions.
\end{itemize}

\section{Related Work}

\subsection{Tiny-Object Detection}

Recent tiny-object detectors strengthen weak target representations through multi-scale aggregation, contextual modeling, and feature enhancement. Among them, PKINet~\cite{cai2024poly} uses multi-scale kernels to capture objects and local context, while FBRT-YOLO~\cite{xiao2025fbrt} uses multi-kernel perception for cross-scale detection. Beyond multi-kernel aggregation, LSKNet~\cite{li2023large} dynamically adjusts large spatial receptive fields to model object-specific contextual ranges, and partial kernels and dual pyramids capture broad context at low cost~\cite{morimitsu2024rpknet,morimitsu2025dpflow}. Complementing these designs, SET~\cite{sun2025set} enhances tiny-object features in the frequency domain.

\subsection{Density-Guided DETR}

DETR~\cite{carion2020detr} formulates object detection as end-to-end set prediction, and subsequent variants improve query initialization, matching, localization, and inference efficiency~\cite{Zhao2024RTDETR,peng2025dfine,li2022dn,zhang2022dino,huang2025deim}. For tiny-object detection, density-guided methods use density to reweight or select features and adapt queries to the target distribution. DQ-DETR~\cite{huang2024dq} applies density-derived spatial and channel attention to encoder features and adjusts the number and positional information of object queries. Dome-DETR~\cite{hu2025dome} uses density-derived masks to focus processing on informative windows through MWAS and adapt query initialization through PAQI. ScaleBridge-Det~\cite{zhao2025bridging} likewise uses predicted density to adjust queries, while its expert routing relies on globally pooled features. Our method further uses density supervision and predicted density priors to guide routing among learned transformations.

\subsection{Visual Mixture-of-Experts}

Visual MoE models route inputs to specialized experts. V-MoE~\cite{riquelme2021scaling} introduces sparse token routing, ViMoE~\cite{han2025vimoe} adds a shared expert, expert-choice routing~\cite{zhou2022mixture} lets experts select tokens, and AdaMV-MoE~\cite{Chen2023AdaMV} adapts expert counts to task complexity. In detection, DAMEX~\cite{jain2023damex} routes by dataset, Dynamic-DINO~\cite{lu2025dynamicdino} applies MoE tuning, YOLO-Master~\cite{lin2026yolomaster} routes by image-level scene complexity, and GigaMoE~\cite{li2026gigamoe} routes gigapixel regions by sparsity-derived importance. By contrast, we route dense spatial tokens among multi-kernel experts under density-support supervision and let predicted local density select decoder-memory experts.

\begin{figure*}[t]
	\centering
	\includegraphics[width=\textwidth]{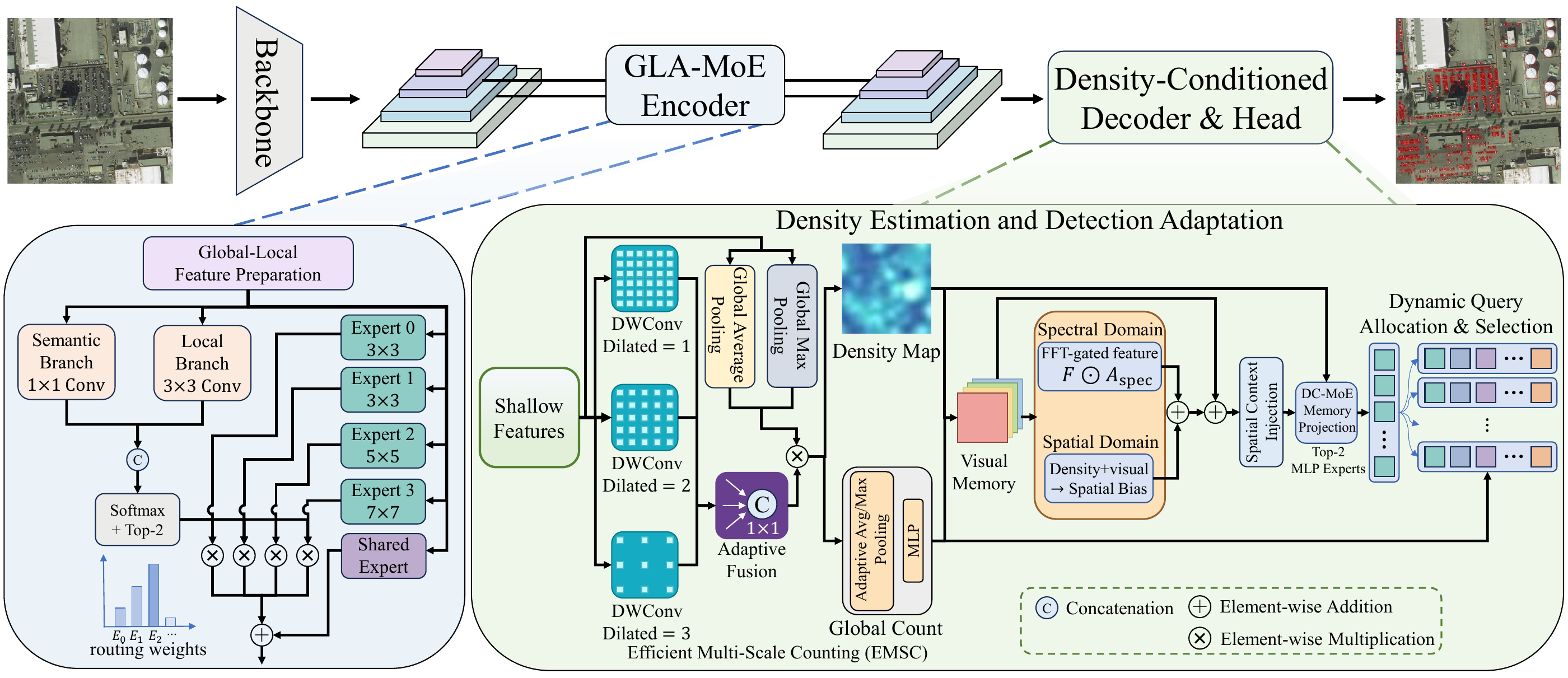}
	\caption{Overview of DAMoE-DETR. GLA-MoE provides density-support-guided multi-kernel routing, while EMSC supplies density cues for DC-MoE memory projection, feature refinement, and dynamic query allocation. In SD-GFE, the arrow between the two addition nodes denotes the output projection in Eq.~\eqref{eq:sd_gfe}.}
	\label{fig2}
\end{figure*}

\section{Method}

Figure~\ref{fig2} illustrates the overall architecture and information flow of DAMoE-DETR. Density-support-guided multi-kernel routing and density-conditioned memory projection enable spatially adaptive feature transformation, while multi-scale density estimation further supports feature refinement and dynamic query allocation.

\subsection{Density-Adaptive Feature Transformation}

\begin{figure}[t]
	\centering
	\includegraphics[width=\linewidth]{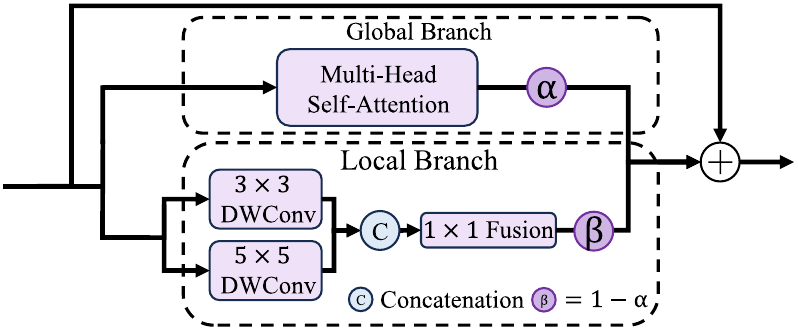}
	\caption{Global--local feature preparation. Self-attention and parallel $3\times3$/$5\times5$ depthwise convolutions produce complementary features weighted by $\alpha$ and $\beta=1-\alpha$.}
	\label{fig3}
\end{figure}

\noindent\textbf{Global--local feature preparation.}
Before expert routing, each routed level (strides 8 and 16) combines global context with local geometric cues. As shown in Figure~\ref{fig3}, the global branch applies multi-head self-attention, while the local branch uses parallel $3\times3$ and $5\times5$ depthwise convolutions and fuses their outputs with a $1\times1$ convolution. The two branch outputs are weighted by a learnable scalar and added to the input:

\begin{equation}
	\widetilde{X}_{\ell}
	=
	X_{\ell}
	+
	\alpha X_{\ell}^{g}
	+
	(1-\alpha)X_{\ell}^{l},
	\label{eq:global_local_preparation}
\end{equation}
where $X_{\ell}^{g}$ and $X_{\ell}^{l}$ denote the outputs of the global and local branches, respectively. Each GLA-MoE block has its own learnable scalar $\alpha$, initialized to $0.5$ for equal weighting. This block-specific fusion thereby provides the router with global context and local geometric cues.

\noindent\textbf{Density-support-guided encoder routing.}

A fixed spatial operator, even with learned global dilation~\cite{peng2019pod}, applies the same receptive field at every location despite region-dependent context demands. In response, GLA-MoE replaces this uniform transformation with four independently parameterized depthwise-convolution experts with kernel sizes $\{3,3,5,7\}$ and an always-active $3\times3$ shared expert. The two independently learned $3\times3$ experts thereby provide additional capacity for fine-scale specialization.

For each spatial token, the router combines semantic cues from a $1\times1$ convolutional branch $f_{\mathrm{sem}}$ with local spatial cues from a $3\times3$ convolutional branch $f_{\mathrm{loc}}$. Density-support supervision guides routing through the objective in Equation~\ref{eq:routing_guidance}. The continuous density map used by DC-MoE is not an input to the GLA-MoE router. At position $i$ of feature level $\ell$, the routing distribution is:

\begin{equation}
	p_{\ell}^{(i)}
	=
	\operatorname{Softmax}
	\left(
	W_r
	\left[
	f_{\mathrm{sem}}(\widetilde{X}_{\ell})^{(i)};
	f_{\mathrm{loc}}(\widetilde{X}_{\ell})^{(i)}
	\right]
	\right).
	\label{eq:gla_router}
\end{equation}
The top two routing probabilities are retained and renormalized as $\widetilde{p}_{\ell}^{(i)}=\operatorname{NormTop2}(p_{\ell}^{(i)})$. The shared and routed expert responses are aggregated as:

\begin{equation}
	Y_{\ell}^{(i)}
	=
	E_{\mathrm{sh}}(\widetilde{X}_{\ell})^{(i)}
	+
	\sum_{e=0}^{3}
	\widetilde{p}_{\ell,e}^{(i)}
	E_e(\widetilde{X}_{\ell})^{(i)}.
	\label{eq:gla_moe}
\end{equation}
Aggregating these responses over all spatial positions yields $Y_{\ell}$. The shared expert provides a common transformation, while the routed experts allow the effective receptive field to vary across locations. The final encoder output is:

\begin{equation}
	X_{\ell}^{\mathrm{out}}
	=
	\widetilde{X}_{\ell}
	+
	W_{\mathrm p}Y_{\ell},
	\label{eq:gla_output}
\end{equation}
where $W_{\mathrm p}$ projects $Y_{\ell}$ to the encoder dimension.

\noindent\textbf{Density-conditioned memory projection.}

DC-MoE conditions the encoder-memory projection used by the decoder on the predicted density map. Let $F^{\ell}$ denote the level-$\ell$ memory feature. Before flattening, local spatial context is injected through a residual depthwise convolution:
\begin{equation}
	F_{\mathrm{spa}}^{\ell}
	=
	\operatorname{LN}
	\left(
	F^{\ell}
	+
	\operatorname{DWConv}_{3\times3}(F^{\ell})
	\right).
	\label{eq:spatial_context_injection}
\end{equation}
The aligned density value $d_i$ is projected by $\phi_{\mathrm d}$ and concatenated with the visual token to determine routing:
\begin{equation}
	p_i^{\mathrm{DC}}
	=
	\operatorname{Softmax}
	\left(
	W_{\mathrm g}
	\left[
	F_{\mathrm{spa}}^{(i)};
	\phi_{\mathrm d}(d_i)
	\right]
	\right).
	\label{eq:dc_router}
\end{equation}
DC-MoE uses four two-layer MLP experts. Specifically, the top two routing probabilities are retained and renormalized as
$\widetilde{p}_i^{\mathrm{DC}}
=
\operatorname{NormTop2}(p_i^{\mathrm{DC}})$.
The corresponding expert responses are then aggregated as:
\begin{equation}
	\widetilde{F}^{(i)}
	=
	\sum_{e=0}^{3}
	\widetilde{p}_{i,e}^{\mathrm{DC}}
	E_e^{\mathrm{DC}}
	\left(
	F_{\mathrm{spa}}^{(i)}
	\right),
	\label{eq:dc_aggregation}
\end{equation}
and the aggregated response is projected and normalized as:
\begin{equation}
	\widehat{F}^{(i)}
	=
	\operatorname{LN}
	\left(
	W_{\mathrm o}\widetilde{F}^{(i)}
	\right).
	\label{eq:dc_projection}
\end{equation}
The experts are learned during training without predefined semantic roles. The resulting density-conditioned memory is subsequently used for query initialization.

\subsection{Density Estimation and Detection Adaptation}

\noindent\textbf{Efficient Multi-Scale Counting (EMSC).}
EMSC processes the highest-resolution (stride-4) encoder output with three parallel dilated depthwise-convolution branches. Their multi-scale responses are fused using learned weights and modulated by a global context gate derived from average- and max-pooled statistics, producing $D_{\mathrm{feat}}$. Separate heads predict a continuous density map $D$ and a global count $C_{\mathrm g}$.

\noindent\textbf{Density-aware feature refinement.}
The Spectral-Density Guided Feature Enhancer (SD-GFE) refines each memory feature $F$ using frequency-aware channel recalibration and density-aware spatial correction. The EMSC representation $D_{\mathrm{feat}}$ is spatially aligned with $F$ and projected to obtain $\overline{D}_{\mathrm{feat}}$, and the refined feature is computed as:

\begin{equation}
	F_{\mathrm{out}}
	=
	F
	+
	\operatorname{Proj}
	\left(
	F\odot A_{\mathrm{spec}}
	+
	\Phi_{\mathrm{dens}}
	\left(
	[F;\overline{D}_{\mathrm{feat}}]
	\right)
	\right),
	\label{eq:sd_gfe}
\end{equation}
where $A_{\mathrm{spec}}$ denotes frequency-aware channel weights derived from pooled FFT magnitudes, $\Phi_{\mathrm{dens}}$ is the density-aware spatial refinement branch, and $\operatorname{Proj}$ maps the combined correction back to the original feature dimension.

\noindent\textbf{Dynamic Query Allocation (DQA).}
DQA adjusts the decoder query budget according to the predicted object count, using the baseline query count $N_0$ as a lower bound. Let $C_{\mathrm s}=\sum_u D_u$ denote the map-integrated count. Combining $C_{\mathrm s}$ with $C_{\mathrm g}$, DQA computes the query proposal as:
\begin{equation}
	q_{\mathrm d}
	=
	\left\lfloor
	\lambda
	\left(
	\frac{C_{\mathrm s}+C_{\mathrm g}}{2}
	\right)^{\gamma}
	\right\rfloor,
	\label{eq:query_proposal}
\end{equation}
and interpolates between $N_0$ and $q_{\mathrm d}$ during training to obtain the query budget:
\begin{equation}
	N_q
	=
	\operatorname{clip}
	\left(
	\left\lfloor
	\eta_t q_{\mathrm d}
	+
	(1-\eta_t)N_0
	\right\rfloor,
	N_0,N_{\max}
	\right).
	\label{eq:dynamic_query}
\end{equation}
After aligning $D$ with the encoder positions, DQA ranks these candidate positions using their classification confidence and corresponding density responses. With $S_{\mathrm{cls},i}$ denoting the maximum category confidence and $\widehat{D}_i=D_i^{1/T}/(\max_j D_j^{1/T}+\epsilon)$, the resulting hybrid score is:
\begin{equation}
	S_{\mathrm{hyb},i}
	=
	S_{\mathrm{cls},i}
	\sqrt{
		\max(
		\eta_t\widehat D_i+1-\eta_t,
		\tau_{\min})
	},
	\label{eq:density_query_score}
\end{equation}
and the top-$N_q$ positions are selected as decoder anchors. During training, $\eta_t$ gradually increases the contribution of density guidance to reduce the influence of unreliable early density estimates on query initialization. At inference, we set $\eta_t=1$ to apply full density guidance to query allocation and anchor ranking. Further architectural details of EMSC, together with the DQA hyperparameters and warm-up schedule, are included in the supplementary material.

\subsection{Training Objectives}

\noindent\textbf{Density supervision.}
Let $G$ denote the count-preserving ground-truth density map. The density-map loss $\mathcal{L}_{\mathrm{map}}$ combines a foreground-weighted squared-error term with an asymmetric underestimation penalty. We supervise the map-integrated count with a Smooth L1 loss $\mathcal{L}_{\mathrm{int}}$ and the independently predicted global count with a log-space L1 loss $\mathcal{L}_{\mathrm{global}}$. Their weighted combination is:
\begin{equation}
	\mathcal{L}_{\mathrm{dens}}
	=
	\lambda_{\mathrm{map}}\mathcal{L}_{\mathrm{map}}
	+
	\lambda_{\mathrm{int}}\mathcal{L}_{\mathrm{int}}
	+
	\lambda_{\mathrm{global}}\mathcal{L}_{\mathrm{global}}.
	\label{eq:density_loss}
\end{equation}

\noindent\textbf{Routing regularization.}
GLA-MoE uses density-thresholded supervision derived from $G$ to guide fine-scale expert routing. The density target is aligned to each routed level and binarized as $M_{\mathrm d}^{\ell,(i)}=\mathbf{1}(G^{\ell,(i)}>\tau_{\mathrm d})$, which is positive only in highly crowded clusters. The pre-selection probabilities of the two $3\times3$ experts, $E_0$ and $E_1$, are summed to obtain the fine-scale routing mass:
\begin{equation}
	\mathcal{L}_{\mathrm{guide}}
	=
	\frac{1}{L}
	\sum_{\ell=1}^{L}
	\frac{1}{|\Omega_\ell|}
	\sum_{i\in\Omega_\ell}
	\operatorname{BCE}
	\left(
	p_{\ell,0}^{(i)}+p_{\ell,1}^{(i)},
	M_{\mathrm d}^{\ell,(i)}
	\right).
	\label{eq:routing_guidance}
\end{equation}
This objective thus raises fine-scale routing mass in crowded clusters and lowers it elsewhere, without enforcing a continuous correspondence between density values and kernel sizes. The GLA-MoE and DC-MoE routers also use a threshold-based load-balancing loss $\mathcal{L}_{\mathrm{lb}}$ to discourage persistent routing concentration.

\noindent\textbf{Overall objective.}
The final objective is:
\begin{equation}
	\mathcal{L}
	=
	\mathcal{L}_{\mathrm{det}}
	+
	\mathcal{L}_{\mathrm{dens}}
	+
	\lambda_{\mathrm{guide}}\mathcal{L}_{\mathrm{guide}}
	+
	\lambda_{\mathrm{lb}}\mathcal{L}_{\mathrm{lb}},
	\label{eq:overall_loss}
\end{equation}
where $\mathcal{L}_{\mathrm{det}}$ denotes the detection loss inherited from the base detector. Detailed definitions of the individual density-loss terms and the threshold-based load-balancing loss are provided in the supplementary material.

\begin{table*}[!t]
	\centering
	\setlength{\tabcolsep}{6pt}
	\begin{tabular}{lcccccccccc}
		\toprule
		Model
		& Params (M)
		& AP
		& $\mathrm{AP}_{50}$
		& $\mathrm{AP}_{75}$
		& $\mathrm{AP}_{vt}$
		& $\mathrm{AP}_{t}$
		& $\mathrm{AP}_{s}$
		& $\mathrm{AP}_{m}$
		& FPS 
		& Latency (ms) \\
		\midrule
		Cascade R-CNN
		& 68.9 & 15.1 & 34.2 & 11.2 & 0.1 & 11.5 & 26.7 & 38.5 & -- & -- \\
		DETR-DC5
		& 41.0 & 10.4 & 32.5 & 3.9 & 3.6 & 9.3 & 13.2 & 24.6 & -- & -- \\
		DetectoRS w/NWD
		& -- & 20.8 & 49.3 & 14.3 & 6.4 & 19.7 & 29.6 & 38.3 & -- & -- \\
		DetectoRS w/RFLA
		& -- & 24.8 & 55.2 & 18.5 & 9.3 & 24.8 & 30.3 & 38.2 & -- & -- \\
		DetectoRS w/SR-TOD
		& -- & 24.0 & 54.6 & 17.1 & 10.1 & 24.8 & 29.3 & -- & -- & -- \\
		DNTR
		& 128.4 & 26.2 & 56.7 & 20.2 & 12.8 & 26.4 & 31.0 & 37.0 & -- & -- \\
		$\text{YOLOv12-X}^{\star}$
		& 53.9 & 16.1 & 33.2 & 13.4 & 5.4 & 17.0 & 21.4 & 28.5 & 96.3 & 10.4 \\
		$\text{Hyper-YOLO-X}^{\star}$
		& 81.4 & 21.3 & 35.7 & 15.3 & -- & -- & -- & -- & 59.7 & 16.8 \\
		$\text{DQ-DETR}^{\star}$
		& 58.7 & 30.2 & 68.6 & 22.3 & 15.3 & 30.5 & 36.5 & 44.6 & 10.5 & 95.2 \\
		$\text{D-FINE-S}^{\star}$
		& 66.1 & 29.0 & 59.8 & 23.7 & 15.1 & 29.5 & 34.7 & 45.7 & 37.7 & 26.5 \\
		DINO-DETR
		& 47.0 & 25.6 & 61.3 & 17.4 & 12.7 & 25.3 & 31.7 & 39.4 & -- & -- \\
		$\text{Dome-DETR-S}^{\star}$
		& 13.2 & 33.3 & 67.5 & \underline{28.9} & 17.8 & \underline{33.3} & 38.4 & 46.4 & 22.3 & 44.8 \\
		Dome-DETR-L
		& 36.0 & \textbf{34.6} & \underline{69.2} & \textbf{32.0} & \underline{19.0} & \textbf{35.6} & \underline{39.8} & 47.3 & -- & -- \\
		$\text{FBRT-YOLO-X}^{\star}$
		& 23.3 & 19.8 & 34.3 & 12.2 & -- & -- & -- & -- & 36.0 & 27.8 \\
		$\text{YOLO26-X}^{\star}$
		& 55.7 & 15.7 & 32.8 & 11.7 & 9.4 & 18.1 & 22.1 & 27.8 & 94.3 & 10.6 \\
		$\text{YOLO-Master-X}^{\star}$
		& 131.1 & 26.8 & 56.1 & 19.0 & 12.8 & 24.9 & 32.7 & 41.7 & 40.4 & 24.8 \\
		FSDC-DETR
		& 40.3 & 32.3 & 63.9 & 28.7 & -- & -- & 31.3 & \underline{48.5} & -- & -- \\
		\textbf{DAMoE-DETR}
		& 79.5 & \underline{34.5} & \textbf{70.2} & \underline{28.9} & \textbf{19.1} & 33.1 & \textbf{41.9} & \textbf{52.9} & 33.9 & 29.5 \\
		\bottomrule
	\end{tabular}
	\caption{Results on AI-TOD-v2. DAMoE-DETR and our re-implemented baselines are trained on trainval and evaluated on test with $800\times800$ inputs. Other accuracy results are taken from the corresponding publications. FPS and latency are measured with batch size 16 under identical settings. $^\star$ denotes our re-implementation. Best and second-best results are in bold and underlined.}
	\label{tab:ai-tod}
\end{table*}

\section{Experiments}

\subsection{Experimental Setup}

\noindent\textbf{Datasets and metrics.}
We evaluate DAMoE-DETR on AI-TOD-v2~\cite{xu2022detecting}, VisDrone~\cite{zhu2021detection}, and HazyDet~\cite{feng2025HazyDet}. We use AI-TOD-v2 as our primary tiny-object benchmark. It contains 28,036 images and 752,745 instances across eight categories, with about 86\% of its targets smaller than $16\times16$ pixels. VisDrone contains 10,209 static UAV images with broader variation in object scale and scene conditions, enabling evaluation beyond predominantly tiny targets. HazyDet contains approximately 383,000 annotated instances from natural and synthetic hazy scenes and supports evaluation under haze-induced visibility degradation. We follow the official training and evaluation splits for all three datasets.

Following the COCO evaluation protocol~\cite{Lin2014MicrosoftCC}, we report AP averaged over IoU thresholds from 0.50 to 0.95. For AI-TOD-v2, we also report $\mathrm{AP}_{50}$, $\mathrm{AP}_{75}$, $\mathrm{AP}_{vt}$, $\mathrm{AP}_{t}$, $\mathrm{AP}_{s}$, and $\mathrm{AP}_{m}$. For VisDrone, we report AP, $\mathrm{AP}_{50}$, and $\mathrm{AP}_{75}$. For HazyDet, we report overall AP and per-category AP. For the re-implemented methods, we further report TIDE~\cite{tide-eccv2020} error contributions to AP.

\noindent\textbf{Implementation details.}
We build DAMoE-DETR on the D-FINE-S detection framework~\cite{peng2025dfine} and adopt ConvNeXt-S~\cite{liu2022convnet} as the backbone. Our configuration uses four feature levels at strides $\{4,8,16,32\}$, a GLA-MoE encoder with a hidden dimension of 256, and a six-layer deformable decoder. GLA-MoE uses four routed depthwise-convolution experts and an always-active shared expert, while DC-MoE uses four two-layer MLP experts. Both routers select the two highest-probability experts for each token. Input images are resized to $800\times800$ for AI-TOD-v2 and VisDrone and to $640\times640$ for HazyDet. We train the model for 160 epochs on eight NVIDIA A800 GPUs using AdamW with a global batch size of 16 and the baseline augmentation pipeline, including photometric distortion, zoom-out, IoU crop, horizontal flip, and scale augmentation.

\subsection{Comparison with State-of-the-Art Detectors}

\noindent\textbf{Results on AI-TOD-v2.}
Table~\ref{tab:ai-tod} compares DAMoE-DETR with two-stage and tiny-object methods~\cite{cai18cascadercnn,xu2022detecting,xu2022rfla,cao2024visible,liu2024dntr}, DETR-based detectors~\cite{carion2020detr,huang2024dq,peng2025dfine,zhang2022dino,hu2025dome,liu2026fsdc}, and YOLO variants~\cite{tian2025yolov12,feng2024hyper,xiao2025fbrt,yolo26_ultralytics,lin2026yolomaster}. DAMoE-DETR achieves 70.2 $\mathrm{AP}_{50}$, 19.1 $\mathrm{AP}_{vt}$, and 41.9 $\mathrm{AP}_{s}$, outperforming Dome-DETR-L by 1.0, 0.1, and 2.1 points, respectively, while its 52.9 $\mathrm{AP}_{m}$ exceeds FSDC-DETR by 4.4 points. It reaches 34.5 AP, only 0.1 below Dome-DETR-L. These results are consistent with feature transformations adapting to spatially varying demands.

\noindent\textbf{Results on VisDrone.}
Table~\ref{tab:visdrone} compares DAMoE-DETR with detectors on VisDrone, including CEASC, UAV-DETR, DDQ-DETR, and FMC-DETR~\cite{ceasc,11246176,zhang2023dense,liang2025fmcdetr}. DAMoE-DETR achieves 38.7 AP and 40.7 $\mathrm{AP}_{75}$, second only to the published Dome-DETR-L (39.0 and 40.8), and its 60.8 $\mathrm{AP}_{50}$ is within 0.3 of the best. These results confirm its effectiveness beyond predominantly tiny-object settings.

\begin{table}[!tb]
	\centering
	\setlength{\tabcolsep}{5.5pt}
	\begin{tabular}{lcccc}
		\toprule
		Model
		& Params (M)
		& AP
		& $\mathrm{AP}_{50}$
		& $\mathrm{AP}_{75}$ \\
		\midrule
		$\text{CEASC}^{\smash{\dagger}}$  & -- & 28.7 & 50.7 & 24.7 \\
		DNTR  & 128.4 & 33.1 & 53.8 & 34.8 \\
		$\text{YOLOv12-X}^{\smash{\dagger}}$  & 59.3 & 27.7 & 42.1 & 29.9 \\
		$\text{Hyper-YOLO-X}^{\star}$  & 81.4 & 32.1 & 50.9 & 33.6 \\
		UAV-DETR  & 42.0 & 31.5 & 51.1 & -- \\
		DQ-DETR   & 58.7 & 37.0 & \underline{60.9} & 37.9 \\
		$\text{D-FINE-S}^{\smash{\dagger}}$  & 11.6 & 31.2 & 53.8 & 36.1 \\
		DINO-DETR & 47.0 & 35.8 & 58.3 & 36.8 \\
		DDQ-DETR  & -- & 26.8 & 46.3 & -- \\
		Dome-DETR-S  & 13.2 & 33.5 & 56.6 & 37.8 \\
		Dome-DETR-M  & 23.9 & 36.1 & 59.8 & 39.4 \\
		Dome-DETR-L  & 36.0 & \textbf{39.0} & \textbf{61.1} & \textbf{40.8} \\
		$\text{FBRT-YOLO-X}^{\star}$ & 23.3 & 33.0 & 54.5 & 34.1 \\
		FMC-DETR-T  & 12.6 & 33.2 & 52.8 & 34.8 \\
		$\text{YOLO26-X}^{\star}$ & 55.7 & 29.3 & 47.8 & 30.3 \\
		$\text{YOLO-Master-X}^{\star}$ & 131.1 & 32.5 & 51.6 & 33.2 \\
		FSDC-DETR & 40.3 & 31.1 & 52.3 & 31.9 \\
		\textbf{DAMoE-DETR} & 79.5 & \underline{38.7} & 60.8 & \underline{40.7} \\
		\bottomrule
	\end{tabular}
	\caption{Results on VisDrone. Models are trained on train and evaluated on val. $^\dagger$Results reported by \citet{hu2025dome}. $^\star$ denotes our re-implementation.}
	\label{tab:visdrone}
\end{table}

\noindent\textbf{Results on HazyDet.}
Table~\ref{tab:hazydet} compares DAMoE-DETR with representative adverse-weather and aerial detectors~\cite{liu2022imageadaptive,ms-dayolo,feng2021tood,Deformable2021}. Under haze-induced degradation, DAMoE-DETR achieves 61.9 AP and 68.3, 46.1, and 71.2 AP for cars, trucks, and buses, exceeding the corresponding best results by 1.4, 0.6, 2.4, and 1.2 points. These consistent gains show that DAMoE-DETR's density-adaptive design remains effective when haze weakens object appearance.

\begin{table}[!tb]
	\centering
	\setlength{\tabcolsep}{5.5pt}
	\begin{tabular}{lcccc}
		\toprule
		Model
		& AP
		& $\mathrm{AP}_{car}$
		& $\mathrm{AP}_{truck}$
		& $\mathrm{AP}_{bus}$ \\
		\midrule
		Cascade R-CNN & 51.6 & 59.0 & 34.2 & 61.7 \\
		IAYOLO & 38.3 & 44.1 & 22.2 & 48.6 \\
		MS-DAYOLO & 48.3 & 59.4 & 28.5 & 57.0 \\
		TOOD & 51.4 & 58.4 & 33.6 & 62.2 \\
		Deformable-DETR & 51.9 & 58.8 & 34.1 & 62.9 \\
		$\text{YOLOv12-X}^{\star}$ & 54.9 & 64.5 & 35.0 & 65.1 \\
		FMC-DETR-B & 54.3 & 63.0 & 36.9 & 62.9 \\
		$\text{YOLO26-X}^{\star}$ & 53.6 & 64.3 & 33.3 & 63.1 \\
		$\text{YOLO-Master-X}^{\star}$ & \underline{60.5} & \underline{67.7} & \underline{43.7} & \underline{70.0} \\
		\textbf{DAMoE-DETR} & \textbf{61.9} & \textbf{68.3} & \textbf{46.1} & \textbf{71.2} \\
		\bottomrule
	\end{tabular}
	\caption{Results on HazyDet. Models are trained on train and evaluated on test. DAMoE-DETR uses $640\times640$ inputs. $^\star$ denotes our re-implementation.}
	\label{tab:hazydet}
\end{table}

\subsection{Ablation Study}

\noindent\textbf{Contribution-level comparison.}
Table~\ref{tab:ablation} clearly isolates the respective contributions of GLA-MoE and the density pathway. Applied independently, GLA-MoE raises AP from 29.0 to 30.9, while the density pathway reaches 32.1 AP and reduces the Miss contribution from 17.51 to 13.97. The former supports spatially adaptive feature transformation in the encoder, whereas the latter highlights the value of density-conditioned memory projection, feature refinement, and query allocation. Combining both pathways thus further increases AP to 34.5 and lowers the Miss contribution to 12.94, confirming that they operate at different detection stages and provide complementary gains.

\begin{table}[!tb]
	\centering
	\begingroup
	\setlength{\tabcolsep}{2pt}
	\begin{tabular}{lccccc}
		\toprule
		Configuration
		& AP
		& $\mathrm{AP}_{50}$
		& $\mathrm{AP}_{vt}$
		& $\mathrm{AP}_{t}$
		& Miss \\
		\midrule
		Baseline
		& 29.0 & 59.8 & 15.1 & 29.5 & 17.51 \\
		Baseline + GLA-MoE
		& 30.9 & 63.0 & 15.9 & 30.2 & 15.51 \\
		Baseline + Density Pathway
		& 32.1 & 65.6 & 16.6 & 30.8 & 13.97 \\
		DAMoE-DETR
		& \textbf{34.5}
		& \textbf{70.2}
		& \textbf{19.1}
		& \textbf{33.1}
		& \textbf{12.94} \\
		\bottomrule
	\end{tabular}
	\endgroup
	\caption{Contribution-level comparison of support-guided encoder routing and the density pathway on AI-TOD-v2.}
	\label{tab:ablation}
\end{table}

\noindent\textbf{Transformation-specific analysis.}
Table~\ref{tab:fine-ablation} examines how spatial routing and density information shape feature adaptation. The encoder ablations expose two complementary requirements. Removing the local routing branch causes the largest drop of 4.1 AP, as semantic cues alone lack the local spatial context needed for location-sensitive expert selection. Even with the multi-kernel architecture intact, discarding density-support guidance reduces AP by 2.9 points and $\mathrm{AP}_{vt}$ by 2.4 points. The relatively sharper loss on very tiny objects highlights the role of this supervision in favoring fine-scale routing in crowded clusters.

The decoder ablations further separate the effects of expert transformation and density conditioning. Replacing DC-MoE with the static baseline projection reduces AP from 34.5 to 30.9. A density-free DC-MoE recovers performance to 32.3 AP, exceeding the static projection by 1.4 points, while restoring density-conditioned routing further raises AP to 34.5. This progression separates the contribution of learned expert transformations from the additional benefit of density conditioning. The losses caused by removing SD-GFE or DQA further show that the density pathway also improves feature refinement and query allocation. Together, these results reveal a progressive adaptation hierarchy from spatially routed encoder processing to density-conditioned memory transformation and detection-resource allocation.

\begin{table}[!tb]
	\centering
	\begingroup
	\setlength{\tabcolsep}{2pt}
	\begin{tabular}{lcccc}
		\toprule
		Configuration
		& AP
		& $\mathrm{AP}_{50}$
		& $\mathrm{AP}_{vt}$
		& $\mathrm{AP}_{t}$ \\
		\midrule
		DAMoE-DETR
		& \textbf{34.5}
		& \textbf{70.2}
		& \textbf{19.1}
		& \textbf{33.1} \\
		w/o local routing branch
		& 30.4 & 62.4 & 14.9 & 29.1 \\
		w/o density-support guidance
		& 31.6 & 65.6 & 16.7 & 31.3 \\
		w/o SD-GFE
		& 31.2 & 64.0 & 15.6 & 29.3 \\
		w/o density-conditioned routing
		& 32.3 & 66.5 & 17.1 & 30.8 \\
		w/o DC-MoE projection
		& 30.9 & 63.4 & 15.5 & 28.9 \\
		w/o DQA
		& 31.8 & 64.5 & 16.3 & 29.7 \\
		\bottomrule
	\end{tabular}
	\endgroup
	\caption{Component ablation on AI-TOD-v2. Each variant modifies only the specified component of DAMoE-DETR while keeping the remaining settings unchanged.}
	\label{tab:fine-ablation}
\end{table}

\begin{table}[!tb]
	\centering
	\setlength{\tabcolsep}{10pt}
	\begin{tabular}{lcccc}
		\toprule
		Group
		& $P_{3\times3}$
		& $P_{5\times5}$
		& $P_{7\times7}$
		& $\bar{k}$ \\
		\midrule
		Background
		& 0.001 & 0.167 & 0.832 & 6.66 \\
		Support Q1
		& 0.022 & 0.662 & 0.316 & 5.59 \\
		Support Q2
		& 0.037 & 0.723 & 0.240 & 5.41 \\
		Support Q3
		& 0.052 & 0.757 & 0.191 & 5.28 \\
		Support Q4
		& 0.076 & 0.788 & 0.136 & 5.12 \\
		\bottomrule
	\end{tabular}
	\caption{Pre-selection GLA-MoE routing on AI-TOD-v2. Object-support tokens are split into ascending local-density quartiles Q1--Q4; $\bar{k}=3P_{3\times3}+5P_{5\times5}+7P_{7\times7}$.}
	\label{tab:routing-density}
\end{table}

\begin{table}[!tb]
	\centering
	\begingroup
	\setlength{\tabcolsep}{12pt}
	\begin{tabular}{lccc}
		\toprule
		Model
		& \multicolumn{1}{c}{FP $\downarrow$}
		& \multicolumn{1}{c}{FN $\downarrow$}
		& \multicolumn{1}{c}{Miss $\downarrow$} \\
		\midrule
		D-FINE-S$^\star$
		& 13.1 & 26.2 & 17.51 \\
		DQ-DETR$^\star$
		& 13.8 & 28.3 & 14.12 \\
		Dome-DETR-S$^\star$
		& 19.6 & 25.3 & 18.38 \\
		YOLO-Master-X$^\star$
		& 14.2 & 24.9 & 15.77 \\
		DAMoE-DETR
		& \textbf{11.8}
		& \textbf{20.2}
		& \textbf{12.94} \\
		\bottomrule
	\end{tabular}
	\endgroup
	\caption{TIDE error analysis. Lower values indicate smaller error contributions, and $^\star$ denotes our re-implementation.}
	\label{tab:error-analysis}
\end{table}

\begin{figure*}[!t]
	\centering
	\includegraphics[width=\textwidth]{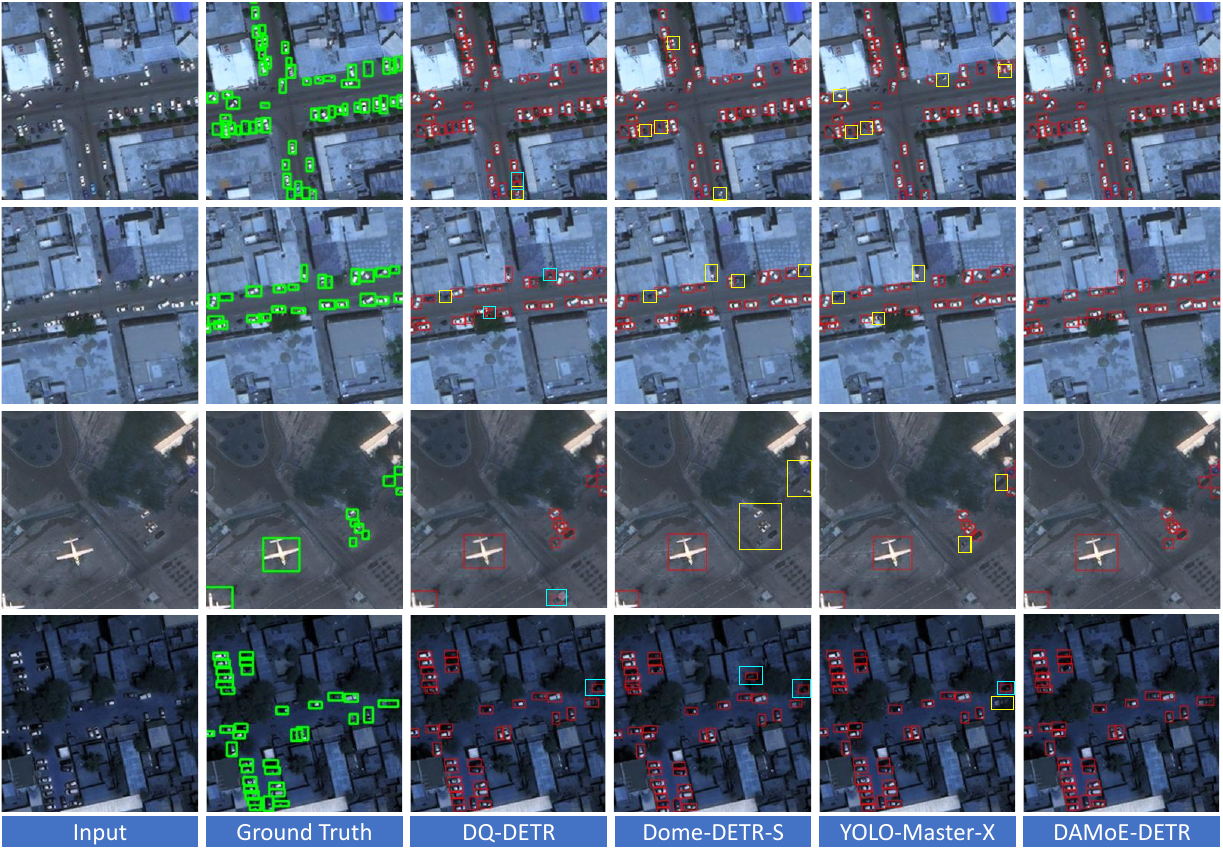}
	\caption{Qualitative comparison on crowded and density-heterogeneous AI-TOD-v2 scenes. Yellow boxes indicate missed detections, and cyan boxes indicate false positives.}
	\label{fig:qualitative}
\end{figure*}

\noindent\textbf{Routing response to local density.}
Table~\ref{tab:routing-density} reveals a redistribution of receptive-field preferences with local density. We aggregate the pre-selection probabilities as $P_{3\times3}=p_0+p_1$, $P_{5\times5}=p_2$, and $P_{7\times7}=p_3$. Background tokens rely on the $7\times7$ expert, yielding an expected kernel size of 6.66. Within object-support regions, the $5\times5$ expert remains dominant, while increasing density gradually shifts probability mass from the $7\times7$ expert toward the $3\times3$ experts. From the sparsest to the densest quartile, $P_{3\times3}$ increases from 0.022 to 0.076, $P_{7\times7}$ decreases from 0.316 to 0.136, and the expected kernel size falls from 5.59 to 5.12. The persistent dominance of the $5\times5$ expert indicates that the learned routing adjusts around a stable mid-scale preference rather than assigning discrete kernels by density level. GLA-MoE thus adapts receptive fields through a smooth redistribution across experts, favoring broader context for background and sparse regions and localized processing in denser regions.

\subsection{Detection Error Analysis}

Table~\ref{tab:error-analysis} analyzes FP, FN, and Miss contributions using TIDE. Under identical post-processing, DAMoE-DETR yields the lowest dAP contribution for all three error types among the compared implementations. The reductions in FN and Miss indicate smaller AP losses from missed targets, while the lower FP is consistent with reduced background confusion. Together with Figure~\ref{fig:qualitative}, these results link the gains to better target preservation and background suppression.

\subsection{Qualitative Analysis}

Figure~\ref{fig:qualitative} focuses on crowded and density-heterogeneous AI-TOD-v2 scenes. In crowded regions, DAMoE-DETR recovers more adjacent instances and preserves compact cluster coverage. When a large structure coexists with sparse tiny targets, it retains them while suppressing spurious responses around the structure. In the lower-contrast dense scene, it also better covers closely spaced targets.

\section{Conclusion}

Density heterogeneity creates distinct feature-processing demands across crowded clusters, isolated targets, and background regions in aerial imagery. DAMoE-DETR extends density guidance to routing among learned transformations in both the encoder and decoder, allowing feature processing itself to adapt to spatially varying scene demands. Experiments on AI-TOD-v2, VisDrone, and HazyDet show strong performance across object scales and visibility conditions.

\section*{Acknowledgments}
This work is supported by the New Generation Artificial Intelligence-National Science and Technology Major Project (2026ZD0126602), the National Natural Science Foundation of China (62576031), the Bei\kern0pt jing Natural Science Foundation under Grant 4264125, the Fundamental Research Funds for the Central Universities (FRF-IDRY-25-003), and the Guangdong Basic and Applied Basic Research Foundation (No.~2024A1515110065).

\bibliography{aaai2027}

\end{document}


\maketitle
	
	\appendix

\section{Optimization and Implementation Details}

This supplement provides the implementation details of DAMoE-DETR and additional analyses omitted from the main paper. We first describe the module configurations, training objectives, and dynamic-query schedule. We also define the ablated variants used in the main experiments. We then report the computational cost and runtime of the framework. Next, we analyze how expert routing and query allocation respond to local density. Finally, we evaluate the sensitivity to design choices and loss weights, the accuracy of density and count estimation, and the gains in sparse and dense regions of the same image.

\subsection{Dataset and Evaluation Protocol}

\noindent\textbf{Dataset splits and resolutions.}
We follow the official splits of all three benchmarks. On AI-TOD-v2, models are trained on the trainval split and evaluated on the test split with $800\times800$ inputs. On VisDrone, models are trained on train and evaluated on val with $800\times800$ inputs. On HazyDet, models are trained on train and evaluated on test with $640\times640$ inputs. All reproduced baselines use the same dataset split and input resolution as DAMoE-DETR within each benchmark.

\noindent\textbf{Detection metrics.}
We follow the COCO evaluation protocol and report AP averaged over IoU thresholds from 0.50 to 0.95. AI-TOD-v2 additionally reports $\mathrm{AP}_{50}$, $\mathrm{AP}_{75}$, $\mathrm{AP}_{vt}$, $\mathrm{AP}_{t}$, $\mathrm{AP}_{s}$, and $\mathrm{AP}_{m}$. VisDrone reports AP, $\mathrm{AP}_{50}$, and $\mathrm{AP}_{75}$. HazyDet reports overall AP and category-wise AP for cars, trucks, and buses.

\noindent\textbf{Reproduced-method protocol.}
Accuracy values marked with $\star$ in the main paper are obtained from our re-implementations. These models are trained using the same data split and evaluated using the same image resolution as DAMoE-DETR. Runtime comparisons are measured on a single NVIDIA A800 GPU using the same inference code path, preprocessing, software environment, and numerical precision for all compared implementations. Unmarked accuracy values are taken from the corresponding publications unless stated otherwise. In the VisDrone comparison, rows marked with $\dagger$ are taken from the results reported by \citet{hu2025dome}. Rows taken from publications, including the published Dome-DETR-M/L results on VisDrone, retain their source training protocols and backbone pretraining, which are not uniform across methods.

\noindent\textbf{TIDE error-analysis protocol.}
All re-implemented methods are analyzed using TIDE under identical post-processing settings. TIDE uses a foreground IoU threshold of $t_{\mathrm f}=0.5$ and a background threshold of $t_{\mathrm b}=0.1$.

Under these thresholds, TIDE partitions detection errors into classification, localization, joint classification--localization, duplicate, background, and missed-ground-truth errors. A missed-ground-truth error corresponds to an undetected ground-truth instance that is not already accounted for by classification- or localization-related errors.

For each error type $e$, TIDE applies an oracle that corrects that error while retaining the remaining detector outputs. Its contribution is measured by the resulting AP improvement:

\begin{equation}
	\Delta\mathrm{AP}_{e}
	=
	\mathrm{AP}_{e}^{\mathrm{oracle}}
	-
	\mathrm{AP}.
	\label{eq:tide_error_contribution}
\end{equation}

TIDE also provides complementary false-positive and false-negative analyses. The FP oracle suppresses all false-positive detections. The FN oracle removes the effect of all false negatives from the recall computation. In the main-paper tables, Miss denotes the contribution associated with the missed-ground-truth oracle.

The reported FP, FN, and Miss values are TIDE error contributions. They measure the AP recoverable by correcting the corresponding error category and are not object counts, error rates, or per-image averages. Lower values indicate that the corresponding error category contributes less to the detector's performance degradation.

\subsection{Architecture and Routing Configuration}

DAMoE-DETR is built on D-FINE-S with a ConvNeXt-S backbone. The detector maintains four feature levels with strides $\{4,8,16,32\}$, a hidden dimension of 256, and a six-layer deformable decoder. Routed GLA-MoE blocks are applied to the stride-8 and stride-16 levels. Their outputs, together with the remaining projected feature levels, are subsequently propagated through two post-routing multi-scale GLA-Fusion stages.

\noindent\textbf{GLA-MoE encoder.}
Each GLA-MoE layer contains four routed depthwise-convolution experts with kernel sizes $\{3,3,5,7\}$ and an always-active $3\times3$ shared expert. The two independently learned $3\times3$ experts provide separate fine-scale transformations instead of imposing one predefined dense-region response. A semantic branch implemented by a $1\times1$ convolution and a local spatial branch implemented by a $3\times3$ convolution jointly produce the routing logits. Scale-aware $2\times2$ max pooling is used only when the pooled feature retains at least 15 samples along its shorter spatial dimension. In the global--local preparation, each block uses its own learnable scalar $\alpha$, initialized to 0.5 and left unconstrained during training.

For routing probabilities $p_i\in\mathbb{R}^{E}$ at token $i$, top-2 selection is followed by renormalization:
\begin{equation}
    \widetilde{p}_{i,e}
    =
    \frac{
        p_{i,e}\,\mathbf{1}[e\in\operatorname{Top2}(p_i)]
    }{
        \sum_{j\in\operatorname{Top2}(p_i)}p_{i,j}+\epsilon
    }.
    \label{eq:supp_top2}
\end{equation}
The routed experts and the always-active shared expert are then combined through the residual encoder transformation. No semantic role is manually assigned to an individual expert.

After routed transformation, the four projected feature levels are processed by two successive multi-scale GLA-Fusion stages. In each stage, the feature levels are aligned to a stride-8 anchor resolution using upsampling, $1\times1$ projection, or ADown as required. The aligned features are concatenated and processed by parallel depthwise convolutions with fixed kernel sizes $\{3,5,7,9\}$, followed by pointwise projection. The resulting anchor feature is redistributed across the four pyramid levels and refined with C2f blocks before entering the next stage or the decoder. These fusion stages are non-routed and density-independent; they propagate routed representations across scales and are not included in the density-routing statistics.

\noindent\textbf{DC-MoE decoder projection.}
DC-MoE contains four routed two-layer MLP experts with GELU activation, dropout, internal residual connections, and Layer Normalization. No additional residual connection is applied after expert aggregation and output projection. Before routing, a shared $3\times3$ depthwise convolution restores local spatial context to each decoder-memory level. The aligned density scalar of each token is mapped to a 64-dimensional embedding by two linear layers with dimensions $1\!\rightarrow\!32\!\rightarrow\!64$ and an intermediate GELU activation. This embedding is concatenated with the 256-dimensional visual token to condition top-2 expert selection for decoder-memory projection. For DC-MoE routing and DQA ranking, the density map $D$ is bilinearly resized to each memory level without integral rescaling; these aligned responses serve as spatial cues and are not integrated for counting.

\noindent\textbf{Detailed EMSC formulation.}
Efficient Multi-Scale Counting (EMSC) projects the highest-resolution (stride-4) encoder output with a $1\times1$ convolution into an embedded representation $X_{\mathrm{emb}}$. Three parallel $3\times3$ depthwise-convolution branches with dilation rates $r\in\{1,2,3\}$ produce
\begin{equation}
    B_r
    =
    \operatorname{DWConv}_{3\times3}^{(r)}
    \left(X_{\mathrm{emb}}\right),
    \qquad r\in\{1,2,3\}.
    \label{eq:supp_emsc_branches}
\end{equation}
The branch responses are weighted, concatenated along the channel dimension, and fused by a $1\times1$ convolution with Batch Normalization:
\begin{equation}
\begin{aligned}
    \boldsymbol{\omega}
    &=
    \operatorname{Softmax}(\boldsymbol{\theta}),\\
    B_{\mathrm{cat}}
    &=
    [\omega_1 B_1;\omega_2 B_2;\omega_3 B_3],\\
    D_{\mathrm{fused}}
    &=
    \operatorname{ConvBN}_{1\times1}(B_{\mathrm{cat}}),
\end{aligned}
    \label{eq:supp_emsc_fusion}
\end{equation}
where $[\,;\,]$ denotes channel-wise concatenation. In parallel, global average and maximum pooling extract channel context from $X_{\mathrm{emb}}$:
\begin{equation}
    g_{\mathrm{avg}}
    =
    \operatorname{GAP}(X_{\mathrm{emb}}),
    \qquad
    g_{\mathrm{max}}
    =
    \operatorname{GMP}(X_{\mathrm{emb}}).
    \label{eq:supp_emsc_global_context}
\end{equation}
The pooled descriptors are concatenated and passed through two $1\times1$ convolutions to form a channel gate
\begin{equation}
    a
    =
    \sigma
    \left(
        W_2^{a}\,
        \delta
        \left(
            W_1^{a}
            [g_{\mathrm{avg}};g_{\mathrm{max}}]
        \right)
    \right),
    \label{eq:supp_emsc_context_gate}
\end{equation}
where $\delta$ and $\sigma$ denote ReLU and Sigmoid. The gate modulates the fused representation:
\begin{equation}
    D_{\mathrm{feat}}
    =
    D_{\mathrm{fused}}\odot a.
    \label{eq:supp_emsc_density_representation}
\end{equation}
Separate heads predict the continuous density map and the global count. The density head applies a depthwise convolution and a $1\times1$ convolution, bilinearly upsamples the resulting logits by a factor of 4 to the input-image grid, and then applies a Sigmoid output,
\begin{equation}
    D
    =
    \operatorname{Sigmoid}
    \left(
        h_{\mathrm d}(D_{\mathrm{feat}})
    \right),
    \label{eq:supp_emsc_density_map}
\end{equation}
whereas the global-count head concatenates adaptive global average- and maximum-pooled descriptors from $D_{\mathrm{feat}}$ and applies a three-layer MLP with ReLU activations:
\begin{equation}
\begin{aligned}
    g_{\mathrm{avg}}^{c}
    &=
    \operatorname{vec}\!\left(\operatorname{AGAP}(D_{\mathrm{feat}})\right),\\
    g_{\mathrm{max}}^{c}
    &=
    \operatorname{vec}\!\left(\operatorname{AGMP}(D_{\mathrm{feat}})\right),\\
    h_c
    &=
    [g_{\mathrm{avg}}^{c};g_{\mathrm{max}}^{c}],\\
    C_{\mathrm g}
    &=
    \delta\!\left(
        W_3^{c}\,
        \delta\!\left(
            W_2^{c}\,
            \delta\!\left(W_1^{c}h_c\right)
        \right)
    \right).
\end{aligned}
    \label{eq:supp_emsc_global_count}
\end{equation}
Here, $W_1^{c}$, $W_2^{c}$, and $W_3^{c}$ map $2d\!\rightarrow\!d$, $d\!\rightarrow\!d/2$, and $d/2\!\rightarrow\!1$, respectively. The global-context gate and the global-count head both use average and maximum pooled statistics, but they have separate parameters and operate on $X_{\mathrm{emb}}$ and $D_{\mathrm{feat}}$, respectively. The outputs $D$ and $C_{\mathrm g}$ are the continuous spatial density estimate and the independently predicted nonnegative image-level count.

\noindent\textbf{SD-GFE implementation.}
Spectral-Density Guided Feature Enhancement (SD-GFE) adaptively pools each visual feature to $32\times32$ and applies an orthonormal two-dimensional real FFT. It retains the complete non-redundant magnitude spectrum of size $C\times32\times17$ without manually selecting frequency bands. Frequency-derived channel weights and a density-conditioned spatial bias are then integrated with the original feature through residual projection. Before entering the spatial branch, the density representation is spatially aligned with the visual feature and projected to the required feature dimension. During the first 5,000 training iterations, the feature passed to SD-GFE is detached from the computation graph to stabilize early training.

\subsection{Density Targets and Supervision}

For each ground-truth object, we first map its normalized box coordinates to the density-head output grid and place an impulse at the mapped box center. The impulse map is convolved with a Gaussian kernel of standard deviation $\sigma=15$ density-grid pixels and renormalized so that its spatial integral equals the number of objects.

The density-map objective combines foreground-weighted squared error with an asymmetric penalty for density underestimation. For compactness, let $\Delta_{b,u}=D_{b,u}-G_{b,u}$. We define the per-location loss and its spatial average as
\begin{equation}
\begin{aligned}
    \ell_{b,u}^{\mathrm{map}}
    &=
    (1+20G_{b,u})\Delta_{b,u}^{2}
    \\
    &\quad
    +2\,\mathbf{1}(\Delta_{b,u}<0)
    G_{b,u}|\Delta_{b,u}|,
    \\
    \mathcal{L}_{\mathrm{map}}
    &=
    \frac{1}{B|\Omega|}
    \sum_{b=1}^{B}
    \sum_{u\in\Omega}
    \ell_{b,u}^{\mathrm{map}}.
\end{aligned}
    \label{eq:supp_map_loss}
\end{equation}
The first term emphasizes errors around object regions, while the second penalizes underestimated target density.

For image $b$, define the map-integrated prediction and ground-truth count as
$C_{\mathrm s,b}=\sum_{u\in\Omega}D_{b,u}$ and
$N_{\mathrm{gt},b}=\sum_{u\in\Omega}G_{b,u}$.
Integral consistency is supervised using Smooth L1:
\begin{equation}
    \mathcal{L}_{\mathrm{int}}
    =
    \frac{1}{B}
    \sum_{b=1}^{B}
    \operatorname{SmoothL1}
    \left(
        C_{\mathrm s,b},
        N_{\mathrm{gt},b}
    \right).
    \label{eq:supp_integral_loss}
\end{equation}
Although the global-count head uses ReLU, the criterion additionally applies
$\widetilde{C}_{\mathrm g,b}=\max(C_{\mathrm g,b},0)$ and computes an L1 loss in log-count space:
\begin{equation}
    \mathcal{L}_{\mathrm{global}}
    =
    \frac{1}{B}
    \sum_{b=1}^{B}
    \left|
        \log(1+\widetilde{C}_{\mathrm g,b})
        -
        \log(1+N_{\mathrm{gt},b})
    \right|.
    \label{eq:supp_global_count_loss}
\end{equation}
The complete density objective is
\begin{equation}
    \mathcal{L}_{\mathrm{dens}}
    =
    \lambda_{\mathrm{map}}\mathcal{L}_{\mathrm{map}}
    +
    \lambda_{\mathrm{int}}\mathcal{L}_{\mathrm{int}}
    +
    \lambda_{\mathrm{global}}\mathcal{L}_{\mathrm{global}}.
    \label{eq:supp_density_loss}
\end{equation}
The three terms supervise spatial density estimation, map-integrated count consistency, and image-level counting, respectively.

\subsection{Routing Guidance and Load Balancing}

\noindent\textbf{Density-support guidance.}
The count-preserving Gaussian target is spatially aligned with each routed encoder level, corresponding to strides 8 and 16, and thresholded at $\tau_{\mathrm d}=0.01$ to form
\begin{equation}
    M_{\mathrm d}^{\ell,(i)}
    =
    \mathbf{1}
    \left(
        G^{\ell,(i)}>\tau_{\mathrm d}
    \right).
    \label{eq:supp_support_mask}
\end{equation}
Because experts $E_0$ and $E_1$ both use $3\times3$ kernels, their pre-selection probabilities define the fine-scale response. The routing-guide loss is
\begin{equation}
    \mathcal{L}_{\mathrm{guide}}
    =
    \frac{1}{L}
    \sum_{\ell=1}^{L}
    \frac{1}{|\Omega_\ell|}
    \sum_{i\in\Omega_\ell}
    \operatorname{BCE}
    \left(
        p_{\ell,0}^{(i)}+p_{\ell,1}^{(i)},
        M_{\mathrm d}^{\ell,(i)}
    \right).
    \label{eq:supp_guide_loss}
\end{equation}
Here, $L=2$ denotes the two routed encoder levels. The resulting target is positive only in highly crowded clusters. This objective therefore raises fine-scale routing mass in crowded clusters and lowers it elsewhere, without prescribing a continuous density-to-kernel mapping or assigning a fixed semantic role to an expert. Routed $3\times3$ experts can still be selected outside these clusters, and the shared $3\times3$ expert remains active at every location (Table~\ref{tab:supp:post-routing}).

\noindent\textbf{Expert load balancing.}
For a router with $E$ experts and $N$ routed tokens, let $p_{i,e}$ denote the pre-selection routing probability of token $i$ for expert $e$. We define the mean routing importance as

\begin{equation}
	I_e
	=
	\frac{1}{N}
	\sum_{i=1}^{N}
	p_{i,e},
\end{equation}

and the threshold-based routing participation as

\begin{equation}
	U_e
	=
	\frac{1}{N}
	\sum_{i=1}^{N}
	\mathbf{1}
	\left(
	p_{i,e}
	\geq
	\frac{1}{E}
	\right).
\end{equation}

Here, $U_e$ measures how frequently the probability assigned to expert $e$ reaches or exceeds the uniform-routing probability $1/E$. It therefore represents threshold-based participation rather than the frequency with which the expert is selected by Top-2 routing. The balancing loss for one router is

\begin{equation}
	\mathcal{L}_{\mathrm{bal}}
	=
	E
	\sum_{e=1}^{E}
	I_e U_e.
\end{equation}

The participation indicator is non-differentiable, while gradients flow through the soft importance term $I_e$.

Let $\mathcal{R}_{\mathrm{enc}}$ and $\mathcal{R}_{\mathrm{dec}}$ denote the sets of encoder and decoder routing-logit tensors, respectively. The losses are averaged within each branch and then added:

\begin{equation}
	\mathcal{L}_{\mathrm{lb}}
	=
	\frac{1}{|\mathcal{R}_{\mathrm{enc}}|}
	\sum_{r\in\mathcal{R}_{\mathrm{enc}}}
	\mathcal{L}_{\mathrm{bal}}^{r}
	+
	\frac{1}{|\mathcal{R}_{\mathrm{dec}}|}
	\sum_{r\in\mathcal{R}_{\mathrm{dec}}}
	\mathcal{L}_{\mathrm{bal}}^{r}.
\end{equation}

This objective couples mean routing importance with above-uniform participation frequency to discourage persistent concentration on a small subset of experts.

\subsection{Dynamic Query Allocation and Density Warm-Up}

The baseline density-independent query budget is $N_0=300$, and the maximum budget is $N_{\max}=3000$. Let $C_{\mathrm s}=\sum_u D_u$ be the integral of the full-resolution predicted density map, computed before any memory-level alignment, and $C_{\mathrm g}$ the independent global count. DQA computes
\begin{align}
    q_{\mathrm d}
    &=
    \left\lfloor
        \lambda
        \left(
            \frac{C_{\mathrm s}+C_{\mathrm g}}{2}
        \right)^{\gamma}
    \right\rfloor,
    \label{eq:supp_query_proposal}\\
    N_q
    &=
    \operatorname{clip}
    \left(
        \left\lfloor
            \eta_t q_{\mathrm d}
            +(1-\eta_t)N_0
        \right\rfloor,
        N_0,
        N_{\max}
    \right),
    \label{eq:supp_query_number}
\end{align}
with $\gamma=0.9$. We use $\lambda=10$ on AI-TOD-v2 and $\lambda=5$ on VisDrone and HazyDet.

Candidate positions are ranked by a hybrid visual-density score. For classification confidence $S_{\mathrm{cls},i}$ and bilinearly aligned density response $D_i$, we use
\begin{align}
    \widehat{D}_i
    &=
    \frac{D_i^{1/T}}{
        \max_j D_j^{1/T}+\epsilon
    },
    \label{eq:supp_density_normalization}\\
    S_{\mathrm{hyb},i}
    &=
    S_{\mathrm{cls},i}
    \sqrt{
        \max
        \left(
            \eta_t\widehat{D}_i+1-\eta_t,
            \tau_{\min}
        \right)
    },
    \label{eq:supp_hybrid_score}
\end{align}
where $T=5$, $\epsilon=10^{-6}$, and $\tau_{\min}=0.2$. At inference, $\eta_t=1$.

During early training, $\eta_t=0$ and query initialization depends only on visual confidence. On AI-TOD-v2, density guidance is activated when the moving-average density loss falls below 0.3 or the iteration reaches 14,010, after which $\eta_t$ increases linearly from 0 to 1 over 1,400 iterations. On VisDrone and HazyDet, the density-loss threshold is 0.1, the maximum warm-up is 10,780 iterations, and the transition lasts 1,000 iterations.

\noindent\textbf{Optimization and reproducibility.} 
We optimize all trainable modules using AdamW with $\beta=(0.9,0.999)$ and apply gradient clipping with a maximum norm of 0.1. The learning rate follows a Flat-Cosine schedule with 500 warm-up iterations. The main benchmark and ablation results are obtained from a single run per configuration. We provide the base random seeds $\{2025,2026,2027\}$ for independent repetitions; the kernel-bank, Top-$k$, and loss-weight studies below report means over these three training seeds. During distributed training, each process adds its distributed rank to the selected base seed to avoid identical random streams across GPUs.

\subsection{Architecture and Hyperparameter Summary}

Table~\ref{tab:supp_hyperparameters} consolidates the main architectural, routing, density-supervision, query-allocation, and optimization settings used throughout our experiments. Dataset-specific choices are reported explicitly for AI-TOD-v2, VisDrone, and HazyDet. We set the learning rate to $2\times10^{-4}$ for AI-TOD-v2 and to $1.25\times10^{-4}$ for VisDrone and HazyDet.

\begin{table*}[!t]
	\centering
	\begin{minipage}{0.763\linewidth}
	\setlength{\tabcolsep}{2.5pt}
	\begin{tabularx}{\linewidth}{
			@{}l
			>{\raggedright\arraybackslash}p{0.34\linewidth}
			>{\raggedright\arraybackslash}X@{}
		}
		\toprule
		Group & Setting & Value \\
		\midrule
		Backbone & Architecture & ConvNeXt-S \\
		Detector & Base model & D-FINE-S \\
		Feature pyramid & Strides / hidden dimension & $\{4,8,16,32\}$ / 256 \\
		Decoder & Number of layers & 6 \\
		GLA-MoE & Routed feature levels & Strides 8 and 16 \\
		GLA-MoE & Routed kernels / shared kernel & $\{3,3,5,7\}$ / $3\times3$ \\
		GLA-MoE & Router branches & $1\times1$ semantic, $3\times3$ local spatial \\
		GLA-MoE & Scale-aware pooling rule & Pool only if the shorter output side is $\geq 15$ \\
		GLA-Fusion & Stages / fixed kernel sizes & 2 / $\{3,5,7,9\}$ \\
		GLA-Fusion & Alignment / refinement & Stride-8 anchor / upsampling, ADown, and C2f \\
		DC-MoE & Experts / density embedding & Four two-layer MLP experts / $1\!\rightarrow\!32\!\rightarrow\!64$ \\
		Routing & Number of experts / active experts & 4 / top-2 \\
		EMSC & Dilation rates / branch fusion & $\{1,2,3\}$ / weighted concatenation and $1\times1$ Conv-BN \\
		EMSC & Global-count head & Avg/max pooling and MLP $2d\!\rightarrow\!d\!\rightarrow\!d/2\!\rightarrow\!1$ \\
		SD-GFE & Spectral grid / retained rFFT size & $32\times32$ / $32\times17$ per channel \\
		SD-GFE & Detached input & First 5,000 iterations \\
		DQA & $N_0$ / $N_{\max}$ / $\gamma$ & 300 / 3000 / 0.9 \\
		DQA & Count scale $\lambda$ & 10 (AI-TOD-v2), 5 (VisDrone/HazyDet) \\
		DQA & $T$ / $\tau_{\min}$ / $\epsilon$ & 5 / 0.2 / $10^{-6}$ \\
		DQA & Inference transition coefficient & $\eta_t=1$ \\
		Density target & Gaussian $\sigma$ / threshold $\tau_{\mathrm d}$ & 15 density-grid pixels / 0.01 \\
		Density-map loss & Foreground / underestimation factors & 20 / 2 \\
		Auxiliary losses & Density-map / integral / global-count / routing-guide weights & $(5,0.01,0.1,2)$ \\
		Load balancing & $\lambda_{\mathrm{lb}}$ & 0.1 (AI-TOD-v2), 0.01 (VisDrone/HazyDet) \\
		Optimization & Optimizer / epochs / global batch & AdamW / 160 / 16 \\
		Optimization & AdamW $\beta_1$ / $\beta_2$ & 0.9 / 0.999 \\
		Optimization & Learning rate & $2\times10^{-4}$ (AI-TOD-v2), $1.25\times10^{-4}$ (VisDrone/HazyDet) \\
		Optimization & LR schedule / warm-up & Flat-Cosine / 500 iterations \\
		Optimization & Gradient clipping & Maximum norm 0.1 \\
		Reproducibility & Prespecified base seeds & $\{2025,2026,2027\}$ \\
		Input resolution & AI-TOD-v2 / VisDrone / HazyDet & $800\times800$ / $800\times800$ / $640\times640$ \\
		\bottomrule
	\end{tabularx}
	\caption{Architecture, routing, density-supervision, query-allocation, and optimization settings.}
	\label{tab:supp_hyperparameters}
\end{minipage}
\end{table*}

\section{Additional Ablation Details}

\subsection{Definitions of Component Removals}

All contribution-level and component-level ablations use the same D-FINE-S detector with a ConvNeXt-S backbone, feature pyramid, decoder, initialization, and optimization schedule. They differ only in the components specified by the corresponding variants. The high-level pathway comparison in the main paper uses four independent configurations: D-FINE-S, D-FINE-S with GLA-MoE only, D-FINE-S with the density pathway only, and the full DAMoE-DETR. The density pathway comprises EMSC, SD-GFE, DC-MoE, and DQA, thereby using predicted density information to condition memory projection, refine features, and adapt query allocation. The component removals are defined as follows.

\noindent\textbf{Without the local routing branch.}
The $3\times3$ local spatial branch is removed from the GLA-MoE router. Routing is determined only by the semantic $1\times1$ branch, while the expert bank, shared expert, top-2 selection, and remaining detector remain unchanged. This variant controls for the contribution of the local routing cue without removing expert capacity.

\noindent\textbf{Without density-support guidance.}
We set $\lambda_{\mathrm{guide}}=0$ while retaining the complete GLA-MoE architecture, semantic and local routing branches, routed and shared experts, top-2 selection, density supervision, and all remaining detector components. This configuration corresponds to the ``w/o density-support guidance'' row in the main paper and isolates the contribution of the density-thresholded routing supervision beyond the multi-kernel routing architecture.

\noindent\textbf{Without SD-GFE.}
The spectral-density feature enhancer is bypassed, and its input memory is passed directly to the following projection and query-initialization stages. EMSC, DC-MoE, and DQA remain active.

\noindent\textbf{Without DC-MoE projection.}
The density-conditioned expert projection is replaced with the static decoder-memory projection of the baseline. Continuous density estimation, SD-GFE, and DQA remain active. This variant measures the contribution of DC-MoE memory projection while leaving the remaining density pathway unchanged.

\noindent\textbf{Without density-conditioned routing.}
The density embedding $\phi_{\mathrm d}(d_i)$ is removed from the DC-MoE router input, while the visual-token input, four MLP experts, Top-2 routing, spatial-context injection, expert aggregation, and output projection remain unchanged. EMSC, SD-GFE, and DQA also remain active. This variant isolates the contribution of predicted density to DC-MoE expert selection while preserving the architecture and capacity of the expert projection.

\noindent\textbf{Without DQA.}
The decoder uses the fixed density-independent budget of 300 queries and ranks candidate positions using visual classification confidence only. EMSC, SD-GFE, and DC-MoE remain active.

\subsection{Analysis of the Number of Experts}

To determine whether the improvement follows simply from increasing expert capacity, we vary the number of routed experts while retaining top-2 routing and the remaining training protocol.

\begin{table}[!tb]
    \centering
    \setlength{\tabcolsep}{3pt}
    \begin{tabular*}{\linewidth}{@{\extracolsep{\fill}}lrrrrrr@{}}
        \toprule
        Experts
        & AP
        & $\mathrm{AP}_{50}$
        & $\mathrm{AP}_{vt}$
        & $\mathrm{AP}_{t}$
        & $\mathrm{AP}_{s}$
        & $\mathrm{AP}_{m}$ \\
        \midrule
        2 & 34.2 & 66.8 & 17.6 & 31.7 & 40.6 & 50.5 \\
        4 & \textbf{34.5} & \textbf{70.2} & \textbf{19.1} & \textbf{33.1} & \textbf{41.9} & \textbf{52.9} \\
        6 & 34.0 & 66.0 & 18.5 & 32.8 & 40.6 & 50.2 \\
        \bottomrule
    \end{tabular*}
    \caption{Effect of the number of routed experts on the AI-TOD-v2 test set. Top-2 routing is retained in every configuration.}
    \label{tab:supp_expert_count}
\end{table}

Four experts obtain 34.5 AP and 70.2 $\mathrm{AP}_{50}$. Reducing the expert count to two lowers $\mathrm{AP}_{50}$ by 3.4 points, while increasing it to six lowers $\mathrm{AP}_{50}$ by 4.2 points. These results compare the evaluated expert configurations and show that increasing the number of experts does not consistently improve performance.

\begin{figure*}[t]
	\centering
	\includegraphics[width=\textwidth]{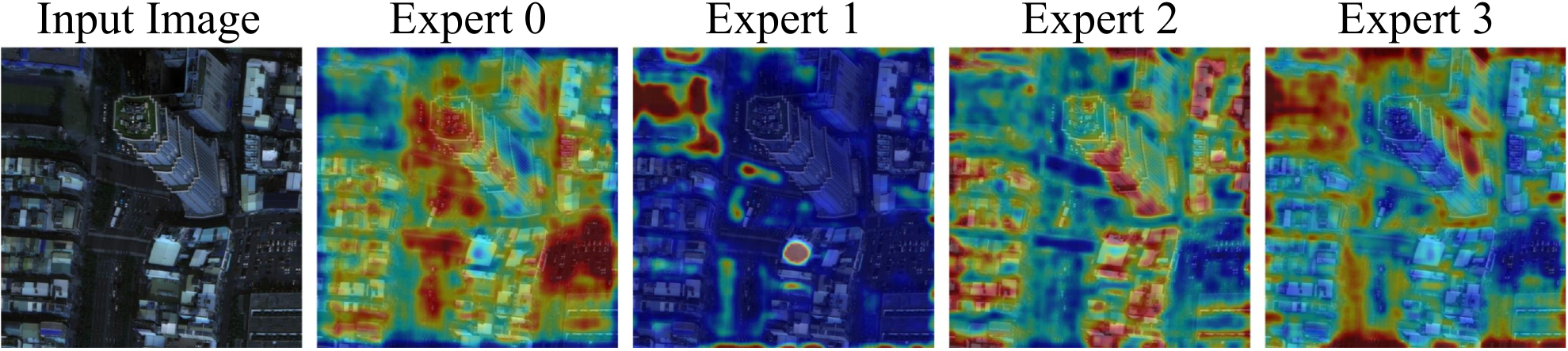}
	\caption{Spatial routing weights produced by the four routed GLA-MoE experts for a common input. Experts 0 and 1 use $3\times3$ kernels, Expert 2 uses a $5\times5$ kernel, and Expert 3 uses a $7\times7$ kernel. The maps illustrate spatially non-uniform routing without assigning fixed semantic roles to individual experts.}
	\label{fig:supp_routing_maps}
\end{figure*}

\section{Efficiency and Complexity}

\begin{table}[!tb]
    \centering
    \begin{tabular*}{\linewidth}{@{\extracolsep{\fill}}lrrr@{}}
        \toprule
        Model & Params (M) & GFLOPs & AP \\
        \midrule
        Cascade R-CNN & 68.9 & $88.7^{\ddagger}$ & 15.1 \\
        DETR-DC5 & 41.0 & $113.1^{\ddagger}$ & 10.4 \\
        DNTR & 128.4 & $298.1^{\ddagger}$ & 26.2 \\
        DINO-DETR & 47.0 & $338.6^{\ddagger}$ & 25.6 \\
        D-FINE-S & 66.1 & 288.1 & 29.0 \\
        DQ-DETR & 58.7 & $1805.4^{\ddagger}$ & 30.2 \\
        Dome-DETR-S & 13.2 & $154.2^{\ddagger}$ & 33.3 \\
        Dome-DETR-L & 36.0 & $358.7^{\ddagger}$ & \textbf{34.6} \\
        DAMoE-DETR & 79.5 & 528.1 & \underline{34.5} \\
        \bottomrule
    \end{tabular*}
    \caption{Accuracy and theoretical complexity on AI-TOD-v2 at $800\times800$. $^\ddagger$Costs reported by \citet{hu2025dome}; the DQ-DETR and Dome-DETR values are dataset-averaged dynamic costs. All other costs are measured on our implementations, and DAMoE-DETR counts all expert branches.}
    \label{tab:supp_complexity}
\end{table}

\begin{table}[!tb]
    \centering
    \setlength{\tabcolsep}{4pt}
    \begin{tabular*}{\linewidth}{@{\extracolsep{\fill}}lrr@{}}
        \toprule
        Profiled module & Params (M) & GFLOPs \\
        \midrule
        Two complete GLA-MoE blocks & 4.72 & 143.92 \\
        DC-MoE projection & 1.13 & 119.51 \\
        \bottomrule
    \end{tabular*}
    \caption{Separate full-module profiles at $800\times800$, counting every expert branch.}
    \label{tab:supp:module-cost}
\end{table}

\subsection{Measurement Protocol}

The main-paper runtime values and all measurements reported below use a single NVIDIA A800 GPU. Unless the batch size is varied explicitly, throughput and average per-image latency are measured with batch size 16 at an input resolution of $800\times800$. All compared re-implementations use the same software environment, numerical precision, preprocessing, and inference code path. Parameter count denotes the number of total parameters, GFLOPs measure theoretical operations for one image, FPS measures end-to-end throughput, and latency reports the corresponding average time per image.

GLA-MoE and DC-MoE retain the two largest routing probabilities, but the current implementation evaluates every expert branch before applying the normalized top-2 weights. The reported measurements therefore do not rely on a specialized sparse-dispatch kernel or claim sparse-execution savings.

\begin{table*}[!t]
    \centering
    \setlength{\tabcolsep}{3pt}
    \begin{tabular*}{\linewidth}{@{\extracolsep{\fill}}lrrrr@{}}
        \toprule
        Model & Params (M) & AP & FPS & Latency (ms/image) \\
        \midrule
        $\text{D-FINE-S}^{\star}$ & 66.1 & 29.0 & 37.7 & 26.5 \\
        $\text{DQ-DETR}^{\star}$ & 58.7 & 30.2 & 10.5 & 95.2 \\
        $\text{Dome-DETR-S}^{\star}$ & 13.2 & 33.3 & 22.3 & 44.8 \\
        $\text{YOLOv12-X}^{\star}$ & 53.9 & 16.1 & 96.3 & 10.4 \\
        $\text{Hyper-YOLO-X}^{\star}$ & 81.4 & 21.3 & 59.7 & 16.8 \\
        $\text{FBRT-YOLO-X}^{\star}$ & 23.3 & 19.8 & 36.0 & 27.8 \\
        $\text{YOLO26-X}^{\star}$ & 55.7 & 15.7 & 94.3 & 10.6 \\
        $\text{YOLO-Master-X}^{\star}$ & 131.1 & 26.8 & 40.4 & 24.8 \\
        \textbf{DAMoE-DETR} & 79.5 & \textbf{34.5} & 33.9 & 29.5 \\
        \bottomrule
    \end{tabular*}
    \caption{Accuracy--efficiency comparison on AI-TOD-v2 at $800\times800$ with batch size 16. All listed runtime values are measured on a single NVIDIA A800 GPU under identical software, precision, preprocessing, and inference settings. $^\star$ denotes our re-implementation.}
    \label{tab:supp_accuracy_efficiency}
\end{table*}

\subsection{Theoretical Cost}

Table~\ref{tab:supp_complexity} separates detection accuracy, parameter count, and theoretical cost for the compared methods on AI-TOD-v2. DAMoE-DETR has a higher theoretical cost than Dome-DETR-L at comparable overall AP, while remaining substantially below DQ-DETR. Relative to the ConvNeXt-S D-FINE-S baseline, the whole framework adds 13.4M parameters and 240.0 GFLOPs.

The reported 528.1 GFLOPs include every expert branch before top-2 aggregation. Consequently, the routing decision changes the feature transformation but does not reduce the executed operations in the current implementation.

Table~\ref{tab:supp:module-cost} profiles the two complete routed GLA-MoE blocks and the DC-MoE projection separately at $800\times800$, counting every expert branch and one multiply--accumulate as two FLOPs. The GLA profile includes in-block attention, local processing, routers, and routed and shared experts, but excludes the GLA-Fusion stages. The DC profile includes spatial preprocessing, density embedding, gates, experts, and output projection; EMSC, SD-GFE, and DQA are outside this scope. These are complete module costs rather than net increments over the baseline components they replace, so their sum is not the whole-framework overhead.

On VisDrone, the published Dome-DETR-S/M/L models use 13.2/23.9/36.0M parameters with average dynamic costs of 176.5/284.6/376.4 GFLOPs~\cite{hu2025dome}.

\begin{table*}[!t]
    \centering
    \setlength{\tabcolsep}{4pt}
    \begin{tabular*}{\linewidth}{@{\extracolsep{\fill}}lrrrrrr@{}}
        \toprule
        \multirow{2}{*}{Model}
        & \multicolumn{3}{c}{FPS}
        & \multicolumn{3}{c}{Latency (ms/image)} \\
        \cmidrule(lr){2-4}\cmidrule(lr){5-7}
        & BS=1 & BS=8 & BS=16
        & BS=1 & BS=8 & BS=16 \\
        \midrule
        Dome-DETR-S & 24.4 & 28.0 & 22.3 & 41.0 & 35.7 & 44.8 \\
        DQ-DETR & 10.9 & 11.1 & 10.5 & 91.7 & 89.9 & 95.2 \\
        DAMoE-DETR & \textbf{26.8} & \textbf{33.3} & \textbf{33.9} & \textbf{37.3} & \textbf{29.9} & \textbf{29.5} \\
        \bottomrule
    \end{tabular*}
    \caption{Throughput and average per-image latency on a single NVIDIA A800 GPU under matched inference settings. Batch size is varied while the software, numerical precision, input resolution, preprocessing, and inference code remain fixed.}
    \label{tab:supp_runtime}
\end{table*}

\subsection{Accuracy--Efficiency Trade-off}

Table~\ref{tab:supp_accuracy_efficiency} expands the batch-size-16 comparison from the main paper. DAMoE-DETR reaches 34.5 AP at 33.9 FPS with 79.5M parameters. Relative to the ConvNeXt-S D-FINE-S baseline, its reported parameter count rises from 66.1M to 79.5M and AP improves by 5.5 points, while reducing throughput by 3.8 FPS and increasing average latency by 3.0 ms/image. Compared with the closest density-guided DETR baselines, DAMoE-DETR improves AP by 4.3 points over DQ-DETR and by 1.2 points over Dome-DETR-S while also providing higher throughput and lower latency.

Most evaluated YOLO variants provide higher throughput, but their AP is lower. DAMoE-DETR gains 18.4 points over YOLOv12-X, 13.2 over Hyper-YOLO-X, and 14.7 over FBRT-YOLO-X. Its gains over YOLO26-X and YOLO-Master-X are 18.8 and 7.7 points. DAMoE-DETR reaches 33.9 FPS at batch size 16, demonstrating  practical throughput under the evaluated setting.

\subsection{Matched Runtime across Batch Sizes}

Table~\ref{tab:supp_runtime} reports throughput and average per-image latency for DAMoE-DETR and the closest density-guided DETR baselines, DQ-DETR and Dome-DETR-S. Batch size is varied while the hardware, software environment, numerical precision, input resolution, preprocessing, and inference code remain fixed.

DAMoE-DETR obtains the highest measured throughput and the lowest average per-image latency among these three implementations at all tested batch sizes. At BS=1, it reaches 26.8 FPS and 37.3 ms/image, compared with 24.4 FPS and 41.0 ms/image for Dome-DETR-S and 10.9 FPS and 91.7 ms/image for DQ-DETR. At BS=16, DAMoE-DETR reaches 33.9 FPS and 29.5 ms/image.

\begin{table}[!tb]
    \centering
    \begin{tabular*}{\linewidth}{@{\extracolsep{\fill}}lr@{}}
        \toprule
        Group & Top-2 includes a routed $3\times3$ expert (\%) \\
        \midrule
        Background & 6.32 \\
        Support Q1 & 13.19 \\
        Support Q2 & 31.07 \\
        Support Q3 & 52.36 \\
        Support Q4 & 75.06 \\
        \bottomrule
    \end{tabular*}
    \caption{Actual GLA-MoE Top-2 inclusion of routed $3\times3$ experts on AI-TOD-v2. The shared expert is excluded.}
    \label{tab:supp:post-routing}
\end{table}

\section{Routing Behavior Analysis}

Figure~\ref{fig:supp_routing_maps} visualizes the spatial routing weights produced by the four routed GLA-MoE experts for a common density-heterogeneous input. The two $3\times3$ experts produce different spatial responses despite sharing the same receptive-field size, while the $5\times5$ and $7\times7$ experts display broader but non-identical support. These maps provide qualitative evidence that routing varies across spatial locations and that experts do not collapse to identical responses.

The visualization does not establish fixed semantic roles for individual experts. The main paper complements these maps with dataset-level pre-selection statistics. Local density is computed exclusively from ground-truth boxes. The normalized box coordinates are first mapped to the density-head output grid, where count-preserving Gaussian targets are generated with $\sigma=15$ density-grid pixels. The resulting target is then bilinearly aligned to each routed encoder level, namely the stride-8 and stride-16 levels. Object-support tokens are identified by rasterizing the ground-truth boxes and applying adaptive max pooling, while all remaining tokens form the Background group. This analysis support differs from the thresholded training target in Eq.~\eqref{eq:supp_support_mask}. For each image and routed encoder level independently, the continuous density values of support tokens define Q1--Q4. Routing probabilities are collected before Top-2 masking and renormalization. For each routed level and density group, the script accumulates routing-probability sums and token counts across all evaluated images. The values reported in the main paper pool both routed levels using token-weighted averaging, obtained by dividing the accumulated probability sum by the total number of tokens in the corresponding group. The routing probabilities are aggregated as
\begin{equation}
    P_{3\times3}=p_0+p_1,
    \qquad
    P_{5\times5}=p_2,
    \qquad
    P_{7\times7}=p_3,
\end{equation}
and the expected kernel size is
\begin{equation}
    \bar{k}
    =
    3P_{3\times3}
    +5P_{5\times5}
    +7P_{7\times7}.
\end{equation}
Across Q1--Q4, $P_{3\times3}$ increases from 0.022 to 0.076, $P_{7\times7}$ decreases from 0.316 to 0.136, and $\bar{k}$ decreases from 5.59 to 5.12. Background tokens strongly favor the $7\times7$ expert, with $\bar{k}=6.66$. These statistics provide dataset-level evidence of a systematic association between local density and receptive-field selection.

\begin{table}[!tb]
    \centering
    \setlength{\tabcolsep}{3pt}
    \begin{tabular*}{\linewidth}{@{\extracolsep{\fill}}lrrrrr@{}}
        \toprule
        \multicolumn{3}{@{}l}{Configuration} & \multicolumn{2}{r}{Params (M)} & AP \\
        \midrule
        \multicolumn{3}{@{}l}{DAMoE-DETR} & \multicolumn{2}{r}{79.54} & \textbf{34.5} \\
        \multicolumn{3}{@{}l}{Static GLA mixing} & \multicolumn{2}{r}{76.92} & 33.6 \\
        \multicolumn{3}{@{}l}{w/o shared expert} & \multicolumn{2}{r}{79.52} & 33.2 \\
        \multicolumn{3}{@{}l}{Post-mixture DC-FiLM} & \multicolumn{2}{r}{79.54} & 33.9 \\
        \midrule
        Configuration & AP & $\mathrm{AP}_{vt}$ & $\mathrm{AP}_{t}$ & $\mathrm{AP}_{s}$ & $\mathrm{AP}_{m}$ \\
        \midrule
        DAMoE-DETR & \textbf{34.5} & \textbf{19.1} & \textbf{33.1} & \textbf{41.9} & \textbf{52.9} \\
        w/o shared expert & 33.2 & 17.3 & 30.9 & 39.3 & 50.0 \\
        \bottomrule
    \end{tabular*}
    \caption{Architectural controls on AI-TOD-v2 (top) and size-wise shared-expert ablation (bottom). The remaining detector components are retained.}
    \label{tab:supp:gla-controls}
\end{table}

\begin{table}[!tb]
    \centering
    \begin{tabular*}{\linewidth}{@{\extracolsep{\fill}}llrr@{}}
        \toprule
        Query count & Ranking & AP & $\Delta$AP \\
        \midrule
        Fixed 300 & Visual & 33.4 & 0.0 \\
        Fixed 300 & Visual--density & 33.8 & +0.4 \\
        Dynamic & Visual & 34.1 & +0.7 \\
        Dynamic & Visual--density & 34.5 & +1.1 \\
        \bottomrule
    \end{tabular*}
    \caption{DQA inference controls on a single full-model checkpoint. Only query quantity and candidate ranking vary; no configuration is retrained. Gains are relative to fixed 300 queries with visual ranking.}
    \label{tab:supp:dqa-inference}
\end{table}

\begin{table}[!tb]
    \centering
    \setlength{\tabcolsep}{3pt}
    \begin{tabular*}{\linewidth}{@{\extracolsep{\fill}}llrrr@{}}
        \toprule
        Checkpoint & DC input & AP & $\Delta$AP & \makecell{Changed\\Top-2 (\%)} \\
        \midrule
        DAMoE-DETR & Predicted & 34.54 & 0.00 & 0.00 \\
        DAMoE-DETR & GT oracle & 35.39 & +0.85 & 8.63 \\
        DAMoE-DETR & Shuffle & 33.38 & $-1.16$ & 15.67 \\
        \midrule
        w/o DQA & Predicted & 31.81 & 0.00 & 0.00 \\
        w/o DQA & GT oracle & 32.18 & +0.36 & 6.15 \\
        w/o DQA & Shuffle & 30.45 & $-1.36$ & 17.36 \\
        \bottomrule
    \end{tabular*}
    \caption{DC-only density interventions on AI-TOD-v2. Changed Top-2 is the percentage of DC-MoE expert sets that differ from each checkpoint's predicted-density reference. The w/o DQA checkpoint uses 300 queries. $\Delta$AP is computed from unrounded AP values.}
    \label{tab:supp:dc-interventions}
\end{table}

\noindent\textbf{Actual Top-2 selection.}
Because the statistics above are computed before Top-2 masking, Table~\ref{tab:supp:post-routing} additionally records the experts actually retained by Top-2 selection, using the same groups. The always-active shared expert is excluded. Within object support, the fraction of tokens whose Top-2 set includes at least one routed $3\times3$ expert rises from 13.19\% in Q1 to 75.06\% in Q4, compared with 6.32\% for background tokens. A routed $3\times3$ expert can therefore enter the selected pair alongside the $5\times5$ expert, which retains the largest mean pre-selection probability. Since all expert branches are executed, inclusion denotes participation in the aggregated mixture rather than conditional branch execution.

\section{Controlled Routing and Query Experiments}

\noindent\textbf{Static mixing and shared-expert controls.}
Table~\ref{tab:supp:gla-controls} distinguishes two GLA-MoE alternatives. Replacing token-dependent routing with learned, input-independent multi-kernel mixing retains the expert bank and shared branch but reduces AP to 33.6. This static control disables GLA Top-2 truncation and its associated guidance and load-balancing objectives. The static control saves 2.62M parameters. Removing only the shared $3\times3$ branch, while retaining the four routed experts, Top-2 selection, and routing guidance, yields 33.2 AP, with declines in all four size groups. These results support both adaptive mixing and the complementary shared local path. Finally, a post-mixture DC-FiLM variant retains visual expert routing in DC-MoE and applies density modulation after expert mixing. At a comparable parameter count, density-conditioned expert selection outperforms it by 0.6 AP. Together with the 2.2 AP drop caused by removing the density input from the DC-MoE router in the main paper, this supports the contribution of density to transformation selection beyond the auxiliary density modules.

\begin{table}[!tb]
    \centering
    \begin{tabular*}{\linewidth}{@{\extracolsep{\fill}}lrr@{}}
        \toprule
        Routed kernel bank & Mean $\Delta$AP & Params (M) \\
        \midrule
        3/3/5/7 (ours) & 0.00 & 79.54 \\
        3/5/5/7 & $-0.28$ & 79.57 \\
        3/5/7/9 & $-0.42$ & 79.69 \\
        \bottomrule
    \end{tabular*}
    \caption{Routed kernel-bank alternatives on AI-TOD-v2. $\Delta$AP is the three-seed mean difference from the 3/3/5/7 configuration within this study.}
    \label{tab:supp:kernel-bank}
\end{table}

\noindent\textbf{Query quantity and position selection.}
We separate the two DQA mechanisms through a $2\times2$ inference test using one trained full-model checkpoint on the AI-TOD-v2 test set (Table~\ref{tab:supp:dqa-inference}). With learned weights fixed, visual--density ranking adds 0.4 AP at 300 queries, while dynamic query counts add 0.7 AP with visual ranking fixed. Combining both yields a 1.1 AP gain over fixed 300 queries with visual ranking. This tests inference-time quantity and ranking changes; the separately trained w/o DQA variant in the main-paper component ablation instead evaluates removing DQA during training and inference. With $N_0/N_{\max}=300/3000$, the per-image query budget on the AI-TOD-v2 val split has a mean of 368.67 and a 90th percentile of 510.

\begin{table*}[!t]
    \centering
    \begin{minipage}[t]{\columnwidth}
    \vspace{0pt}
    \centering
    \begin{tabular*}{\linewidth}{@{\extracolsep{\fill}}lrrr@{}}
        \toprule
        GLA $k$ & DC $k$ & Mean $\Delta$AP & GFLOPs \\
        \midrule
        1 & 2 & $-0.52$ & 529 \\
        2 & 2 & 0.00 & 529 \\
        4 & 2 & $-0.18$ & 529 \\
        2 & 1 & $-0.24$ & 529 \\
        2 & 4 & $-0.08$ & 529 \\
        \bottomrule
    \end{tabular*}
    \caption{Top-$k$ ablation on AI-TOD-v2, relative to $(k_{\mathrm{GLA}},k_{\mathrm{DC}})=(2,2)$. All configurations have 79.54M parameters.}
    \label{tab:supp:topk}
    \end{minipage}\hfill
    \begin{minipage}[t]{\columnwidth}
    \vspace{0pt}
    \centering
    \begin{tabular*}{\linewidth}{@{\extracolsep{\fill}}lr@{}}
        \toprule
        Map & Regional L1 $\downarrow$ \\
        \midrule
        Predicted & \textbf{2.8025} \\
        GT-count uniform & 22.0676 \\
        GT-count shifted & 14.0784 \\
        \bottomrule
    \end{tabular*}
    \caption{Spatial density quality on 256 AI-TOD-v2 val images, measured by the per-image sum of 64 absolute regional-integral errors.}
    \label{tab:supp:spatial-quality}
    \end{minipage}
    \par\medskip
    \centering
    \begin{tabular*}{\linewidth}{@{\extracolsep{\fill}}lrrrrr@{}}
        \toprule
        Target / radius & GT targets & $R_{50}$ baseline & $R_{50}$ perturbed & $R_{75}$ baseline & $R_{75}$ perturbed \\
        \midrule
        Isolated / 32 px & 10,787 & 90.37 & 90.37--90.40 & 52.84 & 52.80--52.87 \\
        Sparse / 32 px & 16,344 & 82.71 & 82.72--82.76 & 42.99 & 42.93--43.01 \\
        Isolated / 64 px & 5,166 & 93.36 & 93.36--93.40 & 57.99 & 57.96--58.03 \\
        Sparse / 64 px & 8,849 & 88.97 & 88.96--88.99 & 48.12 & 48.02--48.14 \\
        \bottomrule
    \end{tabular*}
    \caption{DQA input-noise robustness for isolated and sparse tiny targets on AI-TOD-v2 val. Recall is in percent; perturbed ranges span three noise levels and three inference seeds per level.}
    \label{tab:supp:dqa-noise}
\end{table*}

\noindent\textbf{Fixed-checkpoint density interventions.}
Within each checkpoint, we replace only the density input to DC-MoE with an offline GT oracle or an integral-preserving spatial shuffle, retaining model capacity, learned weights, and all other density inputs. Table~\ref{tab:supp:dc-interventions} shows that the oracle improves AP, whereas disrupting spatial alignment reduces AP and changes the selected experts. Both effects persist in the model trained without DQA at a fixed budget of 300 queries, supporting a contribution from spatially aligned density beyond query-count adaptation.

\section{Design Choices}

\noindent\textbf{Kernel configuration.}
The two independently learned $3\times3$ experts provide separate local transformations alongside $5\times5$ and $7\times7$ context. Table~\ref{tab:supp:kernel-bank} changes the four-expert routed bank while retaining the shared branch, Top-2 selection, routing guidance, and the remaining detector. The adopted 3/3/5/7 bank obtains the highest three-seed mean AP and has fewer parameters than both alternatives. Because routing guidance supervises the combined probability of the routed $3\times3$ experts, this comparison evaluates the kernel bank together with its guidance allocation.

\noindent\textbf{Top-$k$ selection.}
Table~\ref{tab:supp:topk} varies $k$ for one router while fixing the other at 2. Four routed experts remain available, and the GLA-MoE shared branch remains outside Top-$k$. Top-2 gives the highest three-seed mean AP for both routers. Because all expert branches are executed before aggregation, all configurations have the same parameter count and theoretical cost, measured at $800\times800$ with a fixed budget of 369 queries. This fixed-query profile differs slightly from the 528.1 GFLOPs in Table~\ref{tab:supp_complexity}.

\section{Density and Count Estimation Quality}

\noindent\textbf{Count estimates used by DQA.}
On all 2,804 AI-TOD-v2 val images, we evaluate the fused count $\bar C=(C_{\mathrm s}+C_{\mathrm g})/2$ used by DQA. For a count estimate $C_i$ and annotated count $n_i$ in image $i$,
\begin{equation}
\begin{aligned}
\mathrm{MAE}&=\frac{1}{N}\sum_{i=1}^{N}|C_i-n_i|,\\
\mathrm{RMSE}&=\sqrt{\frac{1}{N}\sum_{i=1}^{N}(C_i-n_i)^2}.
\end{aligned}
\label{eq:supp_count_metrics}
\end{equation}
The fused count yields an MAE of 4.2250 and an RMSE of 23.4252 objects per image.

\noindent\textbf{Spatial density accuracy.}
We further evaluate 256 randomly sampled val images. Predicted and GT maps are resized to $128\times128$ for evaluation while preserving each map's own integral, so predictions retain their estimated counts and are not normalized to GT counts. Each map is partitioned into $8\times8$ regions, and the regional error sums the absolute differences between predicted and GT regional integrals over the 64 cells $R_j$:
\begin{equation}
\mathcal E_{\mathrm{reg}}=\frac{1}{N}\sum_{i=1}^{N}\sum_{j=1}^{64}
\left|\sum_{u\in R_j}D_i(u)-\sum_{u\in R_j}G_i(u)\right|.
\label{eq:supp_regional_error}
\end{equation}
Table~\ref{tab:supp:spatial-quality} compares the predictions with uniform and spatially shifted reference maps whose total counts match the GT. The predicted maps yield a much lower regional error despite these references having exact counts, indicating useful spatial structure beyond image-level counting.

\section{Robustness and Training Sensitivity}

\noindent\textbf{DQA input perturbations.}
DQA keeps at least 300 queries, and its density multiplier is bounded below by $\sqrt{\tau_{\min}}$, so density underestimation cannot reduce the budget below the baseline or drive a positive visual score to zero. To assess robustness, we fix the learned weights and all other paths, and perturb the DQA inputs on the 2,804 AI-TOD-v2 val images with per-pixel multiplicative log-normal density noise and independent global-count noise at levels 0.1, 0.3, and 0.5, using three inference seeds per level. Tiny targets satisfy $8\leq\sqrt{wh}<16$ pixels in original-image coordinates; isolated and sparse targets have 0 and 1--2 other GT centers within the specified radius, respectively. Table~\ref{tab:supp:dqa-noise} reports conditional recall at IoU 0.50 and 0.75. The maximum declines are 0.0113 and 0.1017 percentage points, indicating stable recall for isolated and sparse tiny targets.

\begin{table*}[!t]
    \centering
    \begin{minipage}[t]{\columnwidth}
        \vspace{0pt}
\noindent\textbf{Auxiliary loss-weight sensitivity.}
We jointly halve or double the three density-loss weights, and separately halve or double the routing-guidance and load-balancing weights, while fixing all other coefficients. Each setting uses three training seeds. As shown in Table~\ref{tab:supp:loss-sensitivity}, mean AP remains within 0.22 points of the default, with sample standard deviations of 0.0702--0.1343, indicating low sensitivity over the tested factor-of-two range. The load-balancing participation threshold is fixed at the uniform-routing reference $1/E=0.25$ and requires no additional search.
        \par\smallskip
    \centering
    \begin{tabular*}{\linewidth}{@{\extracolsep{\fill}}lrr@{}}
        \toprule
        Weight group & $0.5\times$ $\Delta$AP & $2\times$ $\Delta$AP \\
        \midrule
        Density (joint) & $-0.117$ & $-0.030$ \\
        Routing guidance & $+0.100$ & $-0.220$ \\
        Load balancing & $-0.033$ & $-0.013$ \\
        \bottomrule
    \end{tabular*}
    \caption{Auxiliary loss-weight sensitivity on AI-TOD-v2. Each entry is the three-seed mean difference from the default setting.}
    \label{tab:supp:loss-sensitivity}
    \end{minipage}\hfill
    \begin{minipage}[t]{\columnwidth}
        \vspace{0pt}
\section{Within-Image Density Variation}

To evaluate sparse and dense targets within the same images, we select scenes containing both low-density targets with at most two neighbors and dense targets with at least ten neighbors, where a neighbor is another GT center within 32 pixels in original-image coordinates. For each target group, recall is computed in four object-size bins and averaged with equal bin weights to reduce confounding by size composition. Relative to D-FINE-S, DAMoE-DETR improves size-balanced $R_{50}$ by 4.74 percentage points for sparse targets (1--2 neighbors) and by 9.75 percentage points for dense targets ($\geq10$ neighbors). For dense targets, $R_{75}$ also improves by 8.61 percentage points, indicating better recovery of crowded instances at a stricter localization threshold.
    \end{minipage}
\end{table*}

\bibliography{aaai2027}